\documentclass[letterpaper]{article} 
\usepackage{aaai2027}  
\usepackage[hyphens]{url}  
\usepackage{graphicx} 
\usepackage{natbib}  
\usepackage{caption} 
\usepackage{algorithm}
\usepackage{algpseudocode}
\usepackage{mathtools}

\usepackage{dsfont}
\usepackage{subcaption}

\usepackage{newfloat}
\usepackage{listings}
\DeclareCaptionStyle{ruled}{labelfont=normalfont,labelsep=colon,strut=off} 
\floatstyle{ruled}
\newfloat{listing}{tb}{lst}{}
\floatname{listing}{Listing}

\usepackage{booktabs}

\newtheorem{proposition}{Proposition}

\newtheorem{proof}{Proof}

\usepackage{array}
\usepackage{tabularx}
\usepackage{booktabs}
\usepackage{url}
\usepackage{pifont}
\usepackage{threeparttable}
\usepackage{graphicx}
\usepackage{threeparttable}
\usepackage{multirow}
\newcommand{\xmark}{\ding{55}}

\DeclareMathOperator{\E}{\mathbb{E}}
\DeclareMathOperator{\Loss}{\mathcal{L}}

\DeclareMathOperator{\data}{\mathcal{D}}

\DeclareMathOperator{\normaldist}{\mathcal{N}}

\usepackage{multirow}
\usepackage{makecell}

\usepackage{amssymb}
\providecommand{\xmark}

\title{Feature Space Decoupling and Calibration Re-weighting for Cold-Start Exemplar-Free Class-Incremental Learning}
\author{
    Jeevan Thapa\textsuperscript{\rm 1},
    Rui Li\textsuperscript{\rm 1}\corresponding
}
\affiliations{
    \textsuperscript{\rm 1}Golisano College of Computing and Information Sciences, Rochester Institute of Technology\\

    Rochester, New York, USA \\
    rxlics@rit.edu
}

\begin{document}

\maketitle

\begin{abstract}
Exemplar-free class-incremental learning (EFCIL) must preserve previously learned classes without retaining past examples. Recent methods based on Gaussian class prototypes show promising performance. However, they face two fundamental challenges as the feature extractor evolves. One major obstacle is that new-class features tend to interfere with old-class representations. Although contrastive learning alleviates this issue in warm-start settings, applying it directly in cold-start EFCIL disrupts both old- and new-class representations. Moreover, stored old-class prototypes drift away as the feature space is updated using new-class data. To resolve these problems, we propose a unified two-stage EFCIL framework. In the first stage, we mitigate the representation disruption by decoupling the contrastive-learning space from the classification space. Specifically, we propose to apply contrastive learning in a separate embedding space while leveraging features from the old feature extractor as anchors. We further propose an old-class repulsion mechanism that enhances separation between old- and new-class features to complement the contrastive-learning objective in the classification space. In the second stage, we propose a generic calibration method that derives class-specific calibrators based on estimated prototype-feature similarities. The closed-form weighted least-squares solutions effectively mitigate prototype drift without iterative optimization. In addition, we show that existing calibrators are special cases of ours. Extensive experiments across multiple benchmarks show that our proposed framework achieves state-of-the-art performance.
\end{abstract}


\section{Introduction}
\label{sec:introduction}

\begin{figure}[t]
\centering
\includegraphics[width=0.92\linewidth]{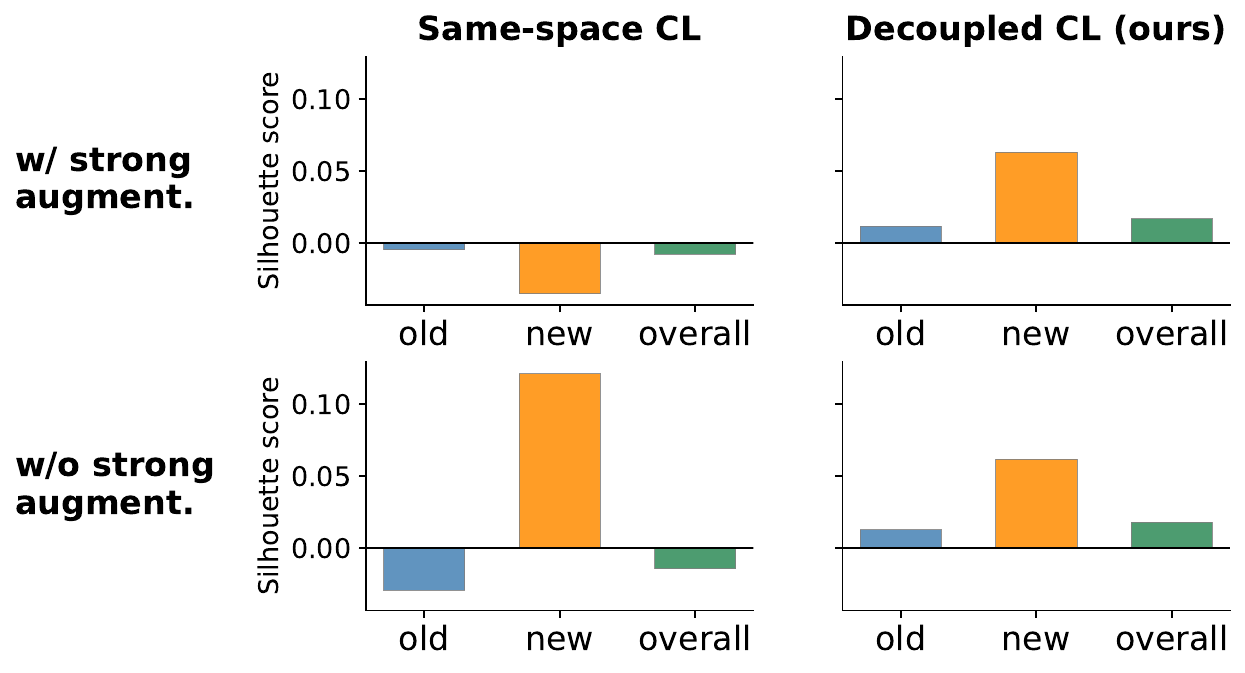}
\caption{Silhouette scores \citep{rousseeuw1987silhouettes} of applying contrastive learning (CL) for cold-start EFCIL (Left Column) and our proposed solution (Right Column), where higher values indicate more coherent class-specific clusters. Directly applying contrastive learning in classification space (Same-space CL) yields less coherent clusters. Removing strong augmentation improves new class separation but weakens old class representations. In contrast, we propose to decouple contrastive learning space from classification space, effectively improving both old and new class representations and overall performance in both settings.}
\label{fig:silhouette_motivation}
\end{figure}

Although exemplar replay \citep{ chaudhry_episodicmemories_2019} mitigates catastrophic forgetting \citep{mccloskey_catastrophic_interference_1989} in Class-incremental learning (CIL), privacy constraints prohibit storing any past samples, motivating exemplar-free CIL (EFCIL) \citep{asadi_prd_2023, xu2026revisiting}. EFCIL with warm-start protocols assigns a large share of classes to a class-rich initial task, enabling strong representation learning before smaller incremental tasks. Cold-start EFCIL, instead, distributes classes evenly across tasks, requiring representations to be developed and preserved progressively as new classes arrive \citep{magistri_EFC_2024, he_dpcr_2025, wang_2025_dcnet, xu2026revisiting}. By eliminating reliance on a disproportionately large base task, cold-start EFCIL provides a more stringent evaluation of continual representation learning and knowledge retention.

\begin{figure*}[ht]
  \centering
  \includegraphics[width=0.9\textwidth]{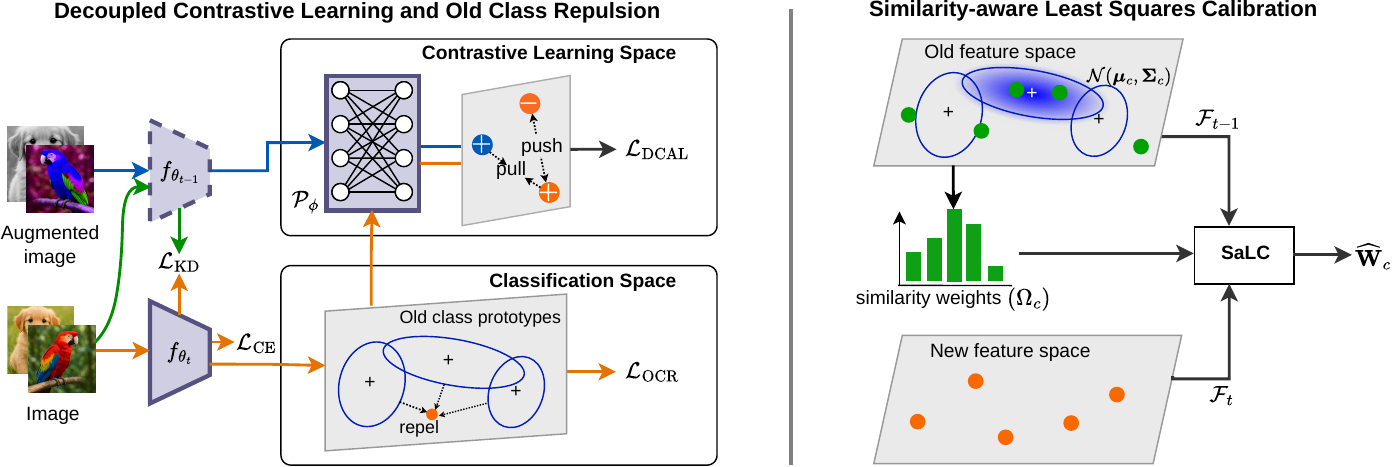}
    \caption{Overview of the proposed cold-start EFCIL framework.
    \textbf{Left}: During incremental training on task $t$, the current feature extractor $f_{\theta_t}$ encodes the input, while the frozen old feature extractor $f_{\theta_{t-1}}$ encodes its augmented view as a cross-task anchor. The decoupler $\mathcal{P}_{\phi}$ maps these features to a separate embedding space in which contrastive learning loss $\mathcal{L}_{\rm DCAL}$ is applied. In the classification space, old-class repulsion loss $\mathcal{L}_{\rm OCR}$ further enhances the separation between new-task features and retained old-class Gaussian prototypes without explicitly compressing features within new classes.
    \textbf{Right}: In the post-training stage, SaLC uses the prototype-feature similarities $\Omega_c$ to estimate a class-specific affine calibrator $\widehat{\mathbf{W}}_c$ for each old class $c$, aligning its stored prototype $\mathcal{N}(\boldsymbol{\mu}_c, \boldsymbol{\Sigma}_c)$ with the new feature space $\mathcal{F}_t$.}
      \label{fig:model_architecture}
\end{figure*}

Recent EFCIL methods achieve competitive performance using Gaussian class prototypes \citep{rypesc_adagauss_2024}. However, continually updating a feature extractor in cold-start EFCIL introduces two challenges. First, in the training stage, new-task features may approach regions occupied by old classes, causing \emph{old–new feature interference} \citep{Li_FCS_2024}. Second, in a post-training stage, retained prototypes remain expressed in the old feature space and become misaligned with updated representations, causing \emph{prototype drift} \citep{rypesc_adagauss_2024, he_dpcr_2025,Xu_2026_dulep}.

Contrastive learning is shown to be effective for reducing old--new feature interference by enhancing feature separation among classes in warm-start EFCIL, combined with strong data augmentation \citep{Li_FCS_2024}. However, for cold-start EFCIL, directly applying this strategy degrades performance. As shown in Figure~\ref{fig:silhouette_motivation} (Left Column), contrastive constraints tend to disrupt both old and new class representations. In particular, we observe that although it improves new-class separation without data augmentation, the class separation gain is at the expense of old-class representations, still resulting in worse overall class separation.

We therefore propose \emph{Decoupled Cross-task Anchored Contrastive Learning} (DCAL) that decouples the contrastive learning space from the classification space for cold-start EFCIL, as in Figure \ref{fig:model_architecture} Left. Specifically, DCAL applies the contrastive objective to an embedding generated by a nonlinear decoupler, rather than directly to the classification space. As new-task inputs are encoded by the evolving extractor, augmented views are encoded by the frozen previous-task extractor to provide stable cross-task anchors in the contrastive learning space. We also use retained old-class prototypes as contrastive negatives to enhance overall separation among both new-task embeddings and old classes. Since DCAL does not explicitly encourage the separation of old and new classes, we further introduce an \emph{Old-Class Repulsion} (OCR) loss in the classification space, which enhances separation between new-task features and old-class Gaussian prototypes without compressing new-class features.

Since the updated extractor changes the feature space, leaving old prototypes misaligned after training, existing prototype-calibration methods generally follow two directions. Translation-based drift-estimation methods \citep{yu_sdc_2020, magistri_EFC_2024} apply proximity-weighted translations, but cannot model covariance drift, scaling, or rotation. Learnable calibration methods can represent more general mappings, but typically fit a shared calibrator through a time-consuming iterative training process \citep{gomezvilla_ldc_2024, rypesc_adagauss_2024}. Moreover, drift varies across classes, even within the same task, as shown in the appendix, suggesting that a single global alignment is inadequate.

To address these limitations, we thus introduce \emph{Similarity-aware Least-Squares Calibration} (SaLC), a generic calibrator that aligns old-class prototypes to the new feature space, as in Figure \ref{fig:model_architecture} (Right). SaLC estimates prototype-feature similarity through their Gaussian representations, and applies resulting weights to derive a class-specific affine calibrator in closed form via least-squares estimation. This formulation effectively mitigates prototype drift, supports translation, scaling, and rotation, and avoids iterative optimization. Furthermore, we show that existing calibration methods are special cases of our similarity-weighted least-squares calibration objective.

In summary, the novel contributions of our proposed unified two-stage EFCIL framework are:
\begin{itemize}
\item To improve cold-start EFCIL performance using contrastive learning, we propose DCAL. This method decouples the contrastive learning space from the classification space to mitigate class representation disruption. DCAL combines the decoupled contrastive objective with cross-task anchoring to encourage discriminative feature representations.

\item To complement DCAL's class-level separation, we introduce OCR to further distinguish new-task features from old-class representations in the classification space.

\item We also propose SaLC, which uses closed-form, similarity-weighted least-squares estimation to calibrate full-covariance Gaussian prototypes for specific classes. SaLC generalizes existing linear and translation-only calibrators, subsuming them as special cases.

\item We conduct comprehensive validation of our proposed framework across multiple standard EFCIL benchmarks. The experimental results demonstrate consistent performance gains over existing baseline methods.
\end{itemize}

\section{Related Work}

\paragraph{Representation learning in EFCIL.}
Frozen-extractor methods retain the representation learned on the initial task \citep{goswami_fecam_2023, 
zhuang_dsal_2024}, thereby avoiding representation drift but limiting adaptation to subsequently introduced classes. Evolving-extractor methods instead update the representation as new classes arrive \citep{wang_polo_2023, tong_mpi_2025}. These methods commonly combine feature distillation with prototypical learning \citep{snell_protonet_2017} and prototype augmentation \citep{zhu_il2a_2021, zhu_SSRE_2022, shi_praaka_2023, malepathirana_napa-vq_2023, shi_prl_2024, kong_yooop_2025} to preserve previously acquired knowledge.

\paragraph{Prototype calibration in cold-start EFCIL.}
Under the cold-start protocol, the absence of a large initial task yields a weaker representation that must adapt more across incremental updates. This increased feature drift causes greater misalignment of stored old-class prototypes, making prototype calibration especially important \citep{ gomezvilla_ldc_2024, xu2026revisiting}. Translation-based methods estimate class-specific drift from proximity-weighted changes in new-task features: SDC \citep{yu_sdc_2020}, EFC \citep{magistri_EFC_2024}, and TEEN \citep{wang2023teen}. Although efficient, such methods cannot capture covariance changes, scaling, or rotation. Learnable approaches instead estimate mappings between successive feature spaces, often using MLPs trained through iterative optimization: LDC \citep{gomezvilla_ldc_2024}, FCS \citep{Li_FCS_2024}, AdaGauss \citep{rypesc_adagauss_2024}; however, they generally use a shared mapping across classes. DPCR derives a closed-form calibration through SVD-based dual projection \citep{he_dpcr_2025}. These approaches establish prototype calibration as an important component of cold-start EFCIL, while efficient class-specific calibration of full-covariance Gaussian prototypes remains underexplored.

\paragraph{Contrastive learning for old--new separation.}
Gaussian-prototype methods such as AdaGauss \citep{rypesc_adagauss_2024},  \citep{hu_clover_2025} achieve strong performance in EFCIL. Although such methods maintain and update old-class prototypes, they do not necessarily prevent new classes from entering regions associated with old classes. FCS \citep{Li_FCS_2024} mitigates this interference through contrastive learning in the classification space and is effective under warm-start EFCIL. However, the suitability of such same-space contrastive constraints is less clear when the representation must be progressively developed throughout the incremental sequence.

More broadly, projection heads or decouplers are commonly used during contrastive training \citep{chen_simclr_2020, zbontar_barlow_twins_2021}. Recent studies further show that contrastive objectives can suppress classification-relevant information when applied directly to the classification space, whereas a decoupler helps preserve richer representations \citep{xue_investigatingprojhead_2024, ouyang_projectionhead-infobottleneck_2025, chaudhry2026project_head_geometry}. This observation motivates studying decoupled contrastive learning for cold-start EFCIL, where improved old--new separation must be balanced against the preservation of an evolving classification space.

\section{Preliminaries}
\subsection{Problem Statement}
CIL considers an incremental sequence of $T$ tasks with datasets $\data=\{\data_1,\ldots,\data_T\}$. Each task dataset $\data_t$ contains samples $\{(\mathbf{x}_i,y_i)\mid y_i\in\mathcal{C}_t\}$, where $\mathcal{C}_t$ is the task-specific label set. Label sets are disjoint across tasks, i.e., $\mathcal{C}_i\cap\mathcal{C}_j=\varnothing$ for $i\ne j$, and task identity is unavailable at inference, requiring prediction over all seen classes $\mathcal{C}_{1:t}=\bigcup_{k=1}^{t}\mathcal{C}_k$. EFCIL prohibits past exemplars. We consider the offline cold-start setting, allowing multiple training epochs on $\data_t$, and train the feature extractor for the first task from scratch instead of initializing from a pre-trained model.
\subsection{EFCIL with Prototype Calibration}

\paragraph{Training on task $t$.}
For each task $t$, the model comprises a feature extractor $f(\cdot;\theta_t): \mathcal{X}\to\mathbb{R}^M$ and a softmax classifier $\varphi_t$. Let \(\mathbf{z}_{t,i}=f_{\theta_t}(\mathbf{x}_i)\) denote the feature representation of sample $\mathbf{x}_i$ using the task-$t$ extractor. A standard EFCIL objective for task $t$ is given by
\begin{equation}
    \Loss_t =
    \Loss_{\mathrm{CE}}(\theta_t,\varphi_t;\data_t)
    +
    \mathds{1}_{t>1}\gamma
    \Loss_{\mathrm{KD}}(\theta_t;\data_t,\theta_{t-1}),\nonumber
\end{equation}
where $\Loss_{\mathrm{CE}}$ is the cross-entropy loss on the current task $\data_t$, and $\Loss_{\mathrm{KD}}$ is a feature-distillation loss between $f_{\theta_t}$ and $f_{\theta_{t-1}}$.

\paragraph{Prototype Creation.}
After training, the prototype mean and covariance $(\boldsymbol{\mu}_c,\boldsymbol{\Sigma}_c)$ of each new class $c$ are estimated using the trained feature extractor $f_{\theta_t}$ as
\begin{align}
    \boldsymbol{\mu}_c
    &=
    \frac{1}{|\mathbf{X}_c|}
    \sum_{\mathbf{x}_i\in\mathbf{X}_c}
    \mathbf{z}_{t,i}, \nonumber\\
    \boldsymbol{\Sigma}_c 
    &=
    \frac{1}{|\mathbf{X}_c|-1}
    \sum_{\mathbf{x}_i\in\mathbf{X}_c}
    \left(\mathbf{z}_{t,i}-\boldsymbol{\mu}_c\right)
    \left(\mathbf{z}_{t,i}-\boldsymbol{\mu}_c\right)^\top\nonumber.
\end{align}
Here, $\mathbf{X}_c$ denotes the set of input samples from class $c$.

\paragraph{Prototype Calibration.}
Feature distillation cannot fully prevent representation drift; therefore, stored old-class prototypes must be aligned with the new feature space. A learnable calibrator $\mathcal{T}_{\zeta}$ is typically trained on new-task samples to map old features to new features:
\begin{equation}
    \zeta_t
    =
    \underset{\zeta}{\arg\min}\;
    \mathbb{E}_{\mathbf{x}_i\sim\data_t}
    \left[
        \left\|
            \mathbf{z}_{t,i}
            -
            \mathcal{T}_{\zeta}
            \left(
                \mathbf{z}_{t-1,i}
            \right)
        \right\|_2^2
    \right]. \nonumber
\end{equation}
Learned mapper $\mathcal{T}_{\zeta_t}$ then calibrates the old-class prototypes.

\section{Unified Cold-start EFCIL Framework}
We propose a unified cold-start EFCIL framework that addresses representation interference during training and prototype drift after feature updates. DCAL applies cross-task anchored contrastive learning in a decoupled embedding space, while OCR separates new-task features from old-class representations in the classification space. SaLC then aligns stored full-covariance Gaussian prototypes with the new feature space using a closed-form, class-specific, similarity-weighted least-squares solution that subsumes existing calibrators as special cases.

\subsection{Decoupled Cross-Task Anchored Contrastive Learning (DCAL)}

We obtain the decoupled embedding with a decoupler \(\mathcal{P}_{\phi}\). For a new sample, let
\(
    \mathbf{z}_{t,i}=f_{\theta_t}(\mathbf{x}_i),
    \)
and
\(
    \mathbf{u}_{t,i}=\mathcal{P}_{\phi}(\mathbf{z}_{t,i}),
\)
where \(\mathbf{z}_{t,i}\) is used for classification and \(\mathbf{u}_{t,i}\) is used for contrastive learning. For cross-task anchoring, an augmented view of the same input is encoded by the frozen old feature extractor and detached,
\(
    \mathbf{z}'_{t-1,i}
    =
    \operatorname{sg}\!\left(f_{\theta_{t-1}}(\mathbf{x}'_i)\right),
\)
and then mapped to the contrastive embedding space,
\(
    \mathbf{u}'_{t-1,i}
    =
    \mathcal{P}_{\phi}(\mathbf{z}'_{t-1,i}).
\)
The old feature extractor provides a stable cross-task reference, and \(\mathcal{P}_{\phi}\) learns the embedding space in which contrastive alignment is performed.

DCAL also uses stored old-class prototypes as contrastive negatives. Since these prototypes are represented in the $f_{\theta_{t-1}}$ feature space, they can be mapped through the decoupler and contrasted against new-task embeddings. We sample features from the stored full-covariance Gaussian prototypes,
\(
    \mathbf{n}_c \sim \normaldist(\boldsymbol{\mu}_c,\boldsymbol{\Sigma}_c)
\)
and define the negative set as
\[
\mathcal{V}^{-}_i
=
\{ \mathbf{u}_{t-1,j}' : y_j \ne y_i \}
\;\cup\;
\{ \mathcal{P}_{\phi}(\mathbf{n}_c) : c \in \mathcal{C}_{1:t-1} \}.
\]
Together, these negatives encourage new-task embeddings to separate from both different-class samples in the current task and from old classes.

Given a mini-batch
\(
    \mathcal{B}
    =
    \{(\mathbf{x}_i,\mathbf{x}'_i,y_i)\}_{i=1}^{B},
\)
we formulate the DCAL loss as:

\begin{equation}
\label{eqn:con_loss}
\begin{aligned}
\Loss_\text{DCAL}
&= -\frac{1}{B}\sum_{i=1}^{B}\frac{1}{|\mathcal{I}^{+}_i|}
\sum_{p\in \mathcal{I}^{+}_i}
\log
\frac{
a_{i,p}
}{
a_{i,p}
+
\sum_{\mathbf{v}\in\mathcal{V}^{-}_i}
\exp\!\left(
\dot{\mathbf{u}}_{t,i}^{\top}
\dot{\mathbf{v}}/\tau
\right)
}, \\
\providecommand{\xmark}_{i,p}
&=
\exp\!\left(
\dot{\mathbf{u}}_{t,i}^{\top}
\dot{\mathbf{u}}_{t-1,p}^{'} / \tau
\right). \nonumber
\end{aligned}
\end{equation}

where \(\mathcal{I}^+_i=\{j: y_j=y_i\}\) is the set of same-class indices for sample \(i\), \(\tau\) is the temperature, and for any vector \(\mathbf{a}\), let
\(
    \dot{\mathbf{a}}
    =
    \mathbf{a} / \|\mathbf{a}\|_2
\).
The objective pulls new embeddings toward same-class anchored embeddings from the frozen old feature extractor, while pushing them away from different classes.

\subsection{Old-Class Repulsion (OCR)}
While DCAL promotes class-level separation through the decoupled space, EFCIL performance ultimately depends on the classification space ${f}_{\theta_t}(\cdot)$, where old and new classes may still overlap. We therefore add an explicit inter-task repulsion term in this space, which repels new-task features from old-class distributions without enforcing attraction within the same class, thereby avoiding over-compression.
\begin{align}
\mathcal{L}_{\rm OCR} &=  \frac{1}{B} \sum_{i=1}^{B} \log \left( \; \sum_{c = 1} ^{|\mathcal{C}_{1:t-1} |}  \exp\!\left(- s_c(\mathbf{x}_i)\right) \right) \nonumber
\end{align}
where $s_c(\mathbf{x})=\left(f_{\theta_t}(\mathbf{x})-\boldsymbol{\mu}_c\right)^\top \boldsymbol{\Sigma}_c^{-1}\left(f_{\theta_t}(\mathbf{x})-\boldsymbol{\mu}_c\right)$ is the Mahalanobis distance between the new-task feature and the old-class prototype $(\boldsymbol{\mu}_c,\boldsymbol{\Sigma}_c)$.

OCR is related to Mahalanobis-based out-of-distribution (OOD) separation. Prior work shows that greater Mahalanobis separation between in-distribution and OOD samples can improve OOD detection \citep{morteza_ProvableOODGEM_2021}. Motivated by this connection, Proposition~\ref{proposition:ocr_inter_cls_gap} analyzes OCR under a shared-covariance Gaussian model. In this setting, decreasing $\mathcal{L}_{\rm OCR}$ increases a lower bound on the minimum Mahalanobis separation between the new-class mean and the old-class means. The result provides a simplified theoretical interpretation of OCR: the loss discourages new-class features from approaching regions associated with old classes, thereby reducing old--new feature interference.
\begin{proposition}[OCR induces a larger inter-class mean gap]
\label{proposition:ocr_inter_cls_gap}
Assume old classes are represented by Gaussian prototypes with means $\{\boldsymbol{\mu}_c\}_{c=1}^{|\mathcal{C}_{1:t-1}|}$ and a shared covariance $\boldsymbol{\Sigma}\succ 0$. Let the new class have feature distribution $\mathbf{z}\sim\mathcal{N}(\boldsymbol{\mu}_{\mathrm{new}},\boldsymbol{\Sigma})$. For each old class $c$, define the Mahalanobis distance
\(
s_c(\mathbf{z})
:= (\mathbf{z}-\boldsymbol{\mu}_c)^\top \boldsymbol{\Sigma}^{-1}
(\mathbf{z}-\boldsymbol{\mu}_c),
\)
and let $M$ denote the feature dimension and define the shifted old-class repulsion loss as
\[
\mathcal{L}_{\rm OCR}'
:= \mathbb{E}_{\mathbf{z}\sim P_{\mathrm{new}}}
\left[\log \sum_{c=1}^{|\mathcal{C}_{1:t-1}|} \exp\!\big(-s_c(\mathbf{z})\big)\right] + M.
\]
Define the Mahalanobis mean gaps
\[
\Delta_c^2
:= (\boldsymbol{\mu}_{\mathrm{new}}-\boldsymbol{\mu}_c)^\top
\boldsymbol{\Sigma}^{-1}(\boldsymbol{\mu}_{\mathrm{new}}-\boldsymbol{\mu}_c),
\quad
\Delta_{\min}^2 := \min_c \Delta_c^2.
\]
Then, the old-class repulsion loss satisfies the certificate
\[
\Delta_{\min}^2 \;\ge\; -\,{\mathcal{L}}_{\rm OCR}'.
\]
\end{proposition}

Hence, reducing $\mathcal{L}_{\rm OCR}'$ (equivalently, $\mathcal{L}_{\rm OCR}$) certifies a larger minimum separation between the new class and its closest old class in the shared covariance Gaussian model. Note that optimizing $\mathcal{L}_{\rm OCR}'$ yields the same gradients as $\mathcal{L}_{\rm OCR}$, as the constant term vanishes during differentiation.

\subsection{Similarity-aware Least-Squares Calibrator (SaLC)}
\label{sec:salc}
To address class-dependent prototype drift without iterative optimization, we formulate prototype calibration as a class-specific, similarity-weighted least-squares problem with a closed-form affine solution. New-task samples that lie closer to an old-class prototype in the previous feature space are more informative for estimating the local feature transition around that prototype. For each old class $c$, we assign each sample a class-specific similarity weight according to its likelihood under the stored old-class Gaussian \(\mathcal{N}(\boldsymbol{\mu}_c,\boldsymbol{\Sigma}_c)\) (justified as importance weighting in Proposition \ref{proposition:salc_importance}):
\begin{equation}
    \omega_i^{(c)}
    =
    \frac{
        \mathcal{N}
        \left(
            \mathbf{z}_{t-1, i};
            \boldsymbol{\mu}_c,\boldsymbol{\Sigma}_c
        \right)
    }{
        \sum_{j=1}^{|\mathcal{D}_t|}
        \mathcal{N}
        \left(
            \mathbf{z}_{t-1, j};
            \boldsymbol{\mu}_c,\boldsymbol{\Sigma}_c
        \right)
    },
    \label{eq:salc_weight_definition}
\end{equation}
where \(\omega_i^{(c)}\geq 0\) and
\(\sum_{i=1}^{|\mathcal{D}_t|}\omega_i^{(c)}=1\). We define the class-specific calibration loss as:
\[
    {\mathcal{L}}^{(c)}(\mathcal{T}_c)
    =
    \sum_{i=1}^{|\mathcal{D}_t|}
    \omega_i^{(c)}
    \left\|
        \mathbf{z}_{t, i}
        -
        \mathcal{T}_c
        \left(
            \mathbf{z}_{t-1, i}
        \right)
    \right\|^2.
    \label{eq:gpc_empirical_loss}
\]

This objective follows the generalized prototype calibration framework described in ``Generalized Prototype Calibration View'' in the appendix, which characterizes calibration methods by their choice of calibrator, similarity-weighting scheme, and prototype statistics to update.

\begin{proposition}[\protect\parbox{0.75\columnwidth}{Similarity weighting approximates\ old-class calibration risk}]
\label{proposition:salc_importance}
Let $p_c(\mathbf{z})=\mathcal{N}(\mathbf{z};\boldsymbol{\mu}_c,\boldsymbol{\Sigma}_c)$ be the stored old-class density and $q_t$ the density of new-task features $\mathbf{z}_{t-1}=f_{\theta_{t-1}}(\mathbf{x})$, $\mathbf{x}\in\mathcal{D}_t$. Assume $p_c\ll q_t$ and a shared local transition $P_c(\mathbf{z}_t\mid\mathbf{z}_{t-1})=Q_t(\mathbf{z}_t\mid\mathbf{z}_{t-1})$. Then the ideal old-class calibration risk of any calibrator $\mathcal{T}_c$ admits the importance-weighted form
\begin{equation*}
    \mathcal{R}_c(\mathcal{T}_c)
    = \mathbb{E}_{p_c}\,\mathbb{E}_{\mathbf{z}_t\mid\mathbf{z}_{t-1}}\!\left[\ell_c\right] 
    = \mathbb{E}_{q_t}\,\mathbb{E}_{\mathbf{z}_t\mid\mathbf{z}_{t-1}}\!\left[\frac{p_c(\mathbf{z}_{t-1})}{q_t(\mathbf{z}_{t-1})}\,\ell_c\right]
    \label{eq:salc_risk}
\end{equation*}
where $\ell_c=\|\mathbf{z}_t-\mathcal{T}_c(\mathbf{z}_{t-1})\|_2^2$. Approximating $q_t$ as locally constant near $\boldsymbol{\mu}_c$ makes the weights proportional to $p_c$; self-normalization then recovers the SaLC weights $\omega_i^{(c)}$ of Eq.~(\ref{eq:salc_weight_definition}).
\end{proposition}

Proposition~\ref{proposition:salc_importance} provides a risk-estimation interpretation of the proposed similarity weights. Although only current-task samples are accessible under EFCIL, feature distillation constrains representation drift, making locally shared feature transitions a reasonable assumption. Furthermore, since $f_{\theta_{t-1}}$ has not been explicitly trained on new classes, their representations are expected to be relatively dispersed in the previous feature space. Accordingly, we approximate $q_t$ as locally constant within the high-density region of each old class, reducing the importance weights to quantities proportional to $p_c$ and yielding a class-conditional calibration objective.

Let \(\mathcal{F}_{t-1}\in\mathbb{R}^{|\mathcal{D}_t|\times M}\) and \(\mathcal{F}_{t}\in\mathbb{R}^{|\mathcal{D}_t|\times M}\) denote the stacked previous and new features of new-task samples, where each row corresponds to one sample. We augment the old-feature matrix as
\(
    \widetilde{\mathcal{F}}_{t-1}
    =
    \left[
        \mathcal{F}_{t-1}
        \;\;
        \mathbf{1}
    \right]
    \in
    \mathbb{R}^{|\mathcal{D}_t|\times (M+1)},
\)
where \(\mathbf{1}\in\mathbb{R}^{|\mathcal{D}_t|}\) is a vector of ones. For class \(c\), we define similarity weights
\(
    \boldsymbol{\Omega}_c
    =
    \operatorname{diag}
    \left(
        \omega_1^{(c)},\ldots,\omega_{|\mathcal{D}_t|}^{(c)}
    \right).
\)
We estimate a class-specific affine calibrator
\(
    \mathcal{T}_c(\mathbf{z})
    =
    \mathbf{W}_c
    \begin{bmatrix}
        \mathbf{z} \\
        1
    \end{bmatrix} \)
with \( \mathbf{W}_c\in\mathbb{R}^{M\times(M+1)},\) by aligning old features with their updated representations through weighted least squares:
\begin{equation}
    \mathcal{L}_{\rm SaLC}^{(c)}
    =
    \operatorname{tr}
    \left[
    \left(
        \mathcal{F}_{t}
        -
        \widetilde{\mathcal{F}}_{t-1}\mathbf{W}_c^\top
    \right)^\top
    \boldsymbol{\Omega}_c
    \left(
        \mathcal{F}_{t}
        -
        \widetilde{\mathcal{F}}_{t-1}\mathbf{W}_c^\top
    \right)
    \right].
    \label{eq:salc_affine_loss} \nonumber
\end{equation}
The closed-form weighted least-squares solution is
\begin{equation}
    \widehat{\mathbf{W}}_c^\top
    =
    \left(
        \widetilde{\mathcal{F}}_{t-1}^{\top}
        \boldsymbol{\Omega}_c
        \widetilde{\mathcal{F}}_{t-1}
    \right)^{-1}
    \widetilde{\mathcal{F}}_{t-1}^{\top}
    \boldsymbol{\Omega}_c
    \mathcal{F}_{t}.
    \label{eq:salc_affine_solution}
\end{equation}
Let
\(
    \widehat{\mathbf{W}}_c
    =
    \left[
        \widehat{\mathbf{A}}_c
        \;\;
        \widehat{\mathbf{b}}_c
    \right],
    \quad
    \widehat{\mathbf{A}}_c\in\mathbb{R}^{M\times M},
    \quad
    \widehat{\mathbf{b}}_c\in\mathbb{R}^{M}.
\)
We update the old Gaussian prototype of class \(c\) by transforming its first- and second-order statistics:
\(
    \boldsymbol{\mu}_c'
    =
    \widehat{\mathbf{A}}_c\boldsymbol{\mu}_c
    +
    \widehat{\mathbf{b}}_c,
    \quad
    \boldsymbol{\Sigma}_c'
    =
    \widehat{\mathbf{A}}_c
    \boldsymbol{\Sigma}_c
    \widehat{\mathbf{A}}_c^\top .
    \label{eq:salc_affine_gaussian_update}
\)
Setting \(\boldsymbol{\Omega}_c=\mathbf{I}_{|\mathcal{D}_t|}\) for all classes yields a class-agnostic, unweighted affine calibrator.

After learning task $t$, we estimate Gaussian prototypes for newly introduced classes with the trained extractor $f_{\theta_t}$, and calibrate existing old-class prototypes using SaLC. At inference, test samples are classified over all observed classes with a Bayes classifier \citep{goswami_fecam_2023}. The decoupler $\mathcal{P}_{\phi}$ is used only to optimize the DCAL objective during training and is discarded afterward.

\section{Experiments}
We compare the performance of our proposed method on three standard datasets CIFAR \cite{krizhevsky_cifar_2009}, TinyImageNet \cite{le_tiny_2015}, and ImageNet100 \cite{russakovsky_imagenet_2015} against existing methods. We also conduct ablation studies to isolate the contribution of each component of the framework, namely DCAL, OCR, and SaLC.
\subsection{Experimental Settings}

\subsubsection{Protocol}
We follow the \textit{offline cold-start} EFCIL protocol used by \citet{rypesc_adagauss_2024} and \citet{xu2026revisiting} to evaluate our method. Under this protocol, the model is trained for multiple epochs on $\data_t$, and the complete set of classes is divided equally across all tasks. 
\begin{table*}[t]
\centering
\caption{Comparison of final accuracy $(\mathrm{Acc}_T)$ and average incremental accuracy $\left(\overline{\mathrm{Acc}}_{1:T}\right)$ on CIFAR100, TinyImageNet, and ImageNet100, averaged over five class orderings unless noted otherwise; $^\dagger$ indicates a single run. Best and second-best results are shown in \textbf{bold} and \underline{underlined}, respectively.}\label{tab:main_table}
\setlength{\tabcolsep}{3.5pt}
{%
\begin{tabular}{l|cccc|cccc|cccc}
\hline
\multirow{3}{*}{\textbf{Method}}
& \multicolumn{4}{c|}{CIFAR100}
& \multicolumn{4}{c|}{TinyImageNet}
& \multicolumn{4}{c}{ImageNet100} \\
\cline{2-13}
& \multicolumn{2}{c}{\(T=10\)}
& \multicolumn{2}{c|}{\(T=20\)}
& \multicolumn{2}{c}{\(T=10\)}
& \multicolumn{2}{c|}{\(T=20\)}
& \multicolumn{2}{c}{\(T=10\)}
& \multicolumn{2}{c}{\(T=20\)} \\
& $\text{Acc}_T$ & $\overline{\text{Acc}}_{1:T}$
& $\text{Acc}_T$ & $\overline{\text{Acc}}_{1:T}$
& $\text{Acc}_T$ & $\overline{\text{Acc}}_{1:T}$
& $\text{Acc}_T$ & $\overline{\text{Acc}}_{1:T}$
& $\text{Acc}_T$ & $\overline{\text{Acc}}_{1:T}$
& $\text{Acc}_T$ & $\overline{\text{Acc}}_{1:T}$ \\
\hline
\multicolumn{13}{c}{\textit{Methods without prototype calibration}} \\
\hline
EWC (PNAS17)
& 31.17 & 49.14 & 17.37 & 31.02
& 17.60 & 32.60 & 11.30 & 26.80
& 24.59 & 39.40 & 12.78 & 26.95 \\

LwF (TPAMI18)
& 32.80 & 53.91 & 17.44 & 38.39
& 26.09 & 45.14 & 15.02 & 32.94
& 37.71 & 56.41 & 18.64 & 40.23 \\

PASS (CVPR21)
& 30.45 & 47.86 & 17.44 & 32.86
& 24.11 & 39.25 & 18.73 & 32.01
& 26.40 & 45.74 & 14.38 & 31.65 \\

IL2A (NeurIPS21)
& 31.70 & 48.40 & 23.00 & 40.20
& 25.30 & 42.00 & 19.80 & 35.50
& 27.70 & 48.40 & 17.50 & 34.90 \\

SSRE (CVPR22)
& 30.40 & 47.26 & 17.52 & 32.45
& 22.93 & 38.82 & 17.34 & 30.62
& 25.42 & 43.76 & 16.25 & 31.15 \\

NAPA (ICCV23)$^\dagger$
& 37.09 & 51.69 & 22.25 & 39.53
& 25.39 & 36.77 & 18.11 & 30.36
& 27.30 & 43.30 & 19.96 & 34.23 \\

PRAKA (ICCV23)
& 41.58 & 54.22 & 32.37 & 45.38
& 30.85 & 43.76 & 24.69 & 36.44
& 38.90$^\dagger$ & 53.46$^\dagger$
& 30.72$^\dagger$ & 45.99$^\dagger$ \\

PRL (NeurIPS24)
& 43.43 & 55.85 & 32.58 & 44.58
& 36.12 & 47.29 & 29.79 & 41.72
& 48.21 & 60.91 & 38.16 & 51.76 \\
\hline
\multicolumn{13}{c}{\textit{Methods with prototype calibration}} \\
\hline
SDC (CVPR20)
& 42.36 & 57.53 & 33.88 & 48.47
& 29.85 & 44.28 & 15.36 & 26.95
& 43.50 & 61.37 & 19.90 & 39.48 \\

FCS (CVPR24)
& 36.15 & 51.22 & 20.22 & 33.47
& 26.54 & 38.02 & 15.41 & 26.57
& 35.74 & 52.00 & 22.77 & 40.07 \\

EFC (ICLR24)
& 44.07 & 59.25 & 33.93 & 49.93
& 33.33 & 46.87 & 28.88 & 41.72
& 50.16 & 63.64 & 39.14 & 52.68 \\

LDC (ECCV24)
& 46.52 & 61.10 & 36.37 & 52.20
& 34.83 & 47.36 & 24.76 & 36.79
& 52.64 & 65.94 & 35.24 & 50.88 \\

AdaGauss (NeurIPS24)
& \underline{51.50} & \underline{63.50}
& \underline{42.40} & \underline{55.08}
& \underline{39.84} & \underline{52.25}
& 31.72 & \underline{45.51}
& 50.78 & 65.21
& \underline{41.53} & 57.15 \\

DPCR (ICML25)
& 49.94 & 61.92 & 39.97 & 53.98
& 35.63 & 48.31 & 27.05 & 41.65
& \textbf{53.32} & \underline{67.12}
& 41.36 & \underline{57.93} \\

CEOS-ACB (CVPR26)
& 46.90 & 60.20 & 34.90 & 48.00
& 35.80 & 49.00 & \underline{31.80} & 44.30
& 52.70 & 65.10 & 41.10 & 53.00 \\
\hline
Ours
& \textbf{56.58} & \textbf{67.54}
& \textbf{46.87} & \textbf{59.39}
& \textbf{41.46} & \textbf{53.71}
& \textbf{34.64} & \textbf{47.72}
& \underline{53.30} & \textbf{67.86}
& \textbf{44.13} & \textbf{60.09} \\
\hline
\end{tabular}%
}

\end{table*}
\subsubsection{Evaluation Metrics}
We evaluate model performance using final accuracy $\text{Acc}_T$ and average incremental accuracy $\overline{\text{Acc}}_{1:T}$. The final accuracy $\text{Acc}_T$ is measured over the union of all observed classes, $\mathcal{C}_{1:T}$, after training on the final task $T$. The average incremental accuracy $\overline{\text{Acc}}_{1:T}$ captures performance throughout the incremental learning process by averaging the accuracies obtained after training each task.
\begin{equation}
    \overline{\text{Acc}}_{1:T} = \frac{1}{T} \sum_{t=1}^T \text{Acc}_t, \nonumber
\end{equation}
where $\text{Acc}_t$ is the accuracy over all observed classes up to task $t$, i.e., $\mathcal{C}_{1:t}$.

\subsubsection{Implementation Details}
\label{sec:implementation_details}
We use ResNet-18 \citep{he_resnet_2016} as the feature extractor and set the feature dimension $M=128$ using a single linear layer. The decoupler for DCAL consists of a linear expansion layer (factor of $\rho=32$), a GELU activation \citep{hendrycks_gelu_2016}, and a final layer that reduces the output back to $M$. We set the DCAL loss weight $\alpha=1$ and temperature $\tau=0.1$. We use an OCR loss weight $\beta=1$ for CIFAR100 and TinyImageNet and $\beta=0.5$ for ImageNet100. We set the distillation weight $\gamma=10$ for CIFAR100 settings and $\gamma=15$ for the larger-scale datasets, TinyImageNet and ImageNet100. We train for $200$ epochs using SGD with a weight decay of $5\times 10 ^{-4}$ and a batch size of $256$. The learning rate starts at $0.1$ and decays by a factor of $10$ after $60$, $120$, and $180$ epochs. We apply self-supervised label augmentation (SLA) with self-supervised rotations \citep{lee_sla_2020} only during the first task, following \citet{magistri_EFC_2024}.

\begin{table}[t]
\caption{Component ablation study on CIFAR-100, averaged over five class orders. DCAL consists of cross-task anchoring (CTA) and the decoupler $\mathcal{P}_\phi$. We use AdaGauss as the baseline.}
\label{tab:ablation_study}
\centering
\setlength{\tabcolsep}{3.2pt}
\begin{tabular}{@{}cccc|cc|cc@{}}
\toprule
& & & & \multicolumn{2}{c|}{$T=10$}
& \multicolumn{2}{c}{$T=20$} \\
\cmidrule(lr){5-6}\cmidrule(l){7-8}
CTA
& $\mathcal{P}_{\phi}$
& OCR
& Calib.
& $\mathrm{Acc}_T$
& $\overline{\mathrm{Acc}}_{1:T}$
& $\mathrm{Acc}_T$
& $\overline{\mathrm{Acc}}_{1:T}$ \\
\midrule

\multicolumn{8}{@{}l}{\textit{w/o Contrastive Learning}} \\
\addlinespace[2pt]

$-$
& $-$
& $\times$
& baseline
& 51.50 & 63.50
& 42.40 & 55.08 \\

$-$
& $-$
& $\times$
& SaLC
& 52.87 & 64.13
& 43.81 & 56.17 \\

\midrule

\multicolumn{8}{@{}l}{\textit{w/ Contrastive Learning}} \\
\addlinespace[2pt]

$\times$
& $\times$ & $\times$
& SaLC
& 52.15 & 64.08
& 43.72 & 56.41 \\
$\times$
& $\checkmark$
& $\times$
& SaLC &
54.51 & 66.71 & 43.99 & 57.80 \\
$\checkmark$
& $\checkmark$
& $\times$
& SaLC
& 55.65 & 66.95
& 44.65 & 57.89 \\

$\checkmark$
& $\checkmark$
& $\checkmark$
& SaLC
& \textbf{56.58} & \textbf{67.54}
& \textbf{46.87} & \textbf{59.39} \\

\midrule

$\checkmark$
& $\checkmark$
& $\checkmark$
& ULC
& 55.30 & 67.32
& 45.10 & 57.87 \\

\bottomrule
\end{tabular}
\end{table}

\begin{figure*}[t]
  \centering
  \includegraphics[width=0.91\linewidth]{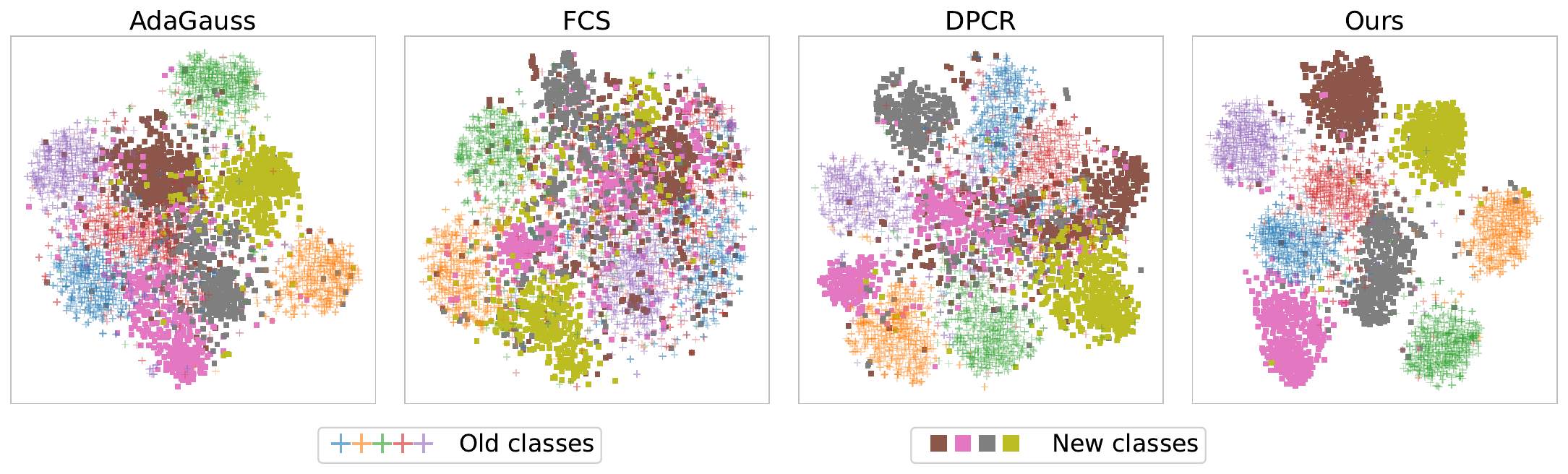}
    \caption{t-SNE visualization of features in the classification space produced by AdaGauss, FCS, DPCR, and our method. Cross markers denote samples from old classes, whereas square markers denote samples from newly introduced classes; colors identify individual classes. Compared with the baselines, our method exhibits more compact class clusters and clearer separation between classes in the t-SNE embedding, providing qualitative evidence of a more discriminative feature geometry.}
  \label{fig:tsne_across_methods}
\end{figure*}
\subsection{Performance Comparison}
We compare our approach with two groups of baselines: (i) methods that update the feature extractor without prototype calibration (EWC~\cite{kirkpatrick_ewc_2017}, LwF~\cite{li_lwf_2017}, PASS~\citep{zhu_pass_2021}, IL2A~\citep{zhu_il2a_2021}, SSRE \citep{zhu_SSRE_2022}, NAPA \citep{malepathirana_napa-vq_2023}, PRAKA~\citep{shi_praaka_2023}, PRL~\citep{shi_prl_2024}); (ii) methods that evolve the feature extractor and perform prototype calibration (SDC~\citep{yu_sdc_2020}, EFC~\citep{magistri_EFC_2024}, FCS~\citep{Li_FCS_2024}, LDC~\citep{gomezvilla_ldc_2024}, AdaGauss~\citep{rypesc_adagauss_2024}, DPCR~\citep{he_dpcr_2025} and CEOS-ACB~\citep{xu2026revisiting}).

Table~\ref{tab:main_table} shows that our method achieves the highest average incremental accuracy in all six evaluated settings and the highest final accuracy in five of six settings. In particular, it substantially outperforms methods that do not calibrate stored prototypes. These results demonstrate the benefit of aligning stored prototypes with the evolving representation, as the mismatch between old-class prototypes and the new feature space can increase over successive tasks. On ImageNet100 with $T = 10$, our method achieves final accuracy comparable to DPCR. On the $T = 10$ settings of CIFAR100 and TinyImageNet, it improves average incremental accuracy by $4.04$ and $1.46$ pp, respectively, over the strongest baseline. On the more challenging ImageNet100 setting with a longer task sequence ($T = 20$), it achieves a $2.16$ percentage-point improvement over the strongest baseline. The t-SNE \citep{van2008tsne} visualization in  Figure~\ref{fig:tsne_across_methods} further shows that our method produces more compact clusters and clearer old--new separation than the baselines, qualitatively supporting the improvements in Table~\ref{tab:main_table}.

\subsection{Ablation Studies}
\label{ablation_study}

To further analyze the contribution of each component, we conduct ablations under multiple incremental settings. Table~\ref{tab:ablation_study} shows that replacing AdaGauss with SaLC improves both metrics, demonstrating the effectiveness of similarity-aware, class-specific prototype calibration. Applying contrastive learning directly in the classification space, as in FCS, provides no consistent improvement over SaLC alone. This suggests that the contrastive and classification objectives may interfere when optimized on the same representation. In contrast, performing contrastive learning in a decoupled representation space leads to better performance. Further incorporating the cross-task anchoring along with decoupler $\mathcal{P}_\phi$ improves performance, together forming our proposed DCAL component. Incorporating OCR on top of DCAL results in further improvements by discouraging overlap between old and new classes in the classification space. The complete model combining SaLC, DCAL, and OCR therefore outperforms other settings.

Finally, under the same DCAL and OCR configuration, SaLC consistently outperforms ULC, with a larger advantage in the longer task sequence. This further supports the effectiveness of similarity-aware weighting for class-specific prototype calibration, particularly as the number of incremental updates increases.

\begin{figure}[ht]
  \centering
  \includegraphics[width=0.97\linewidth]{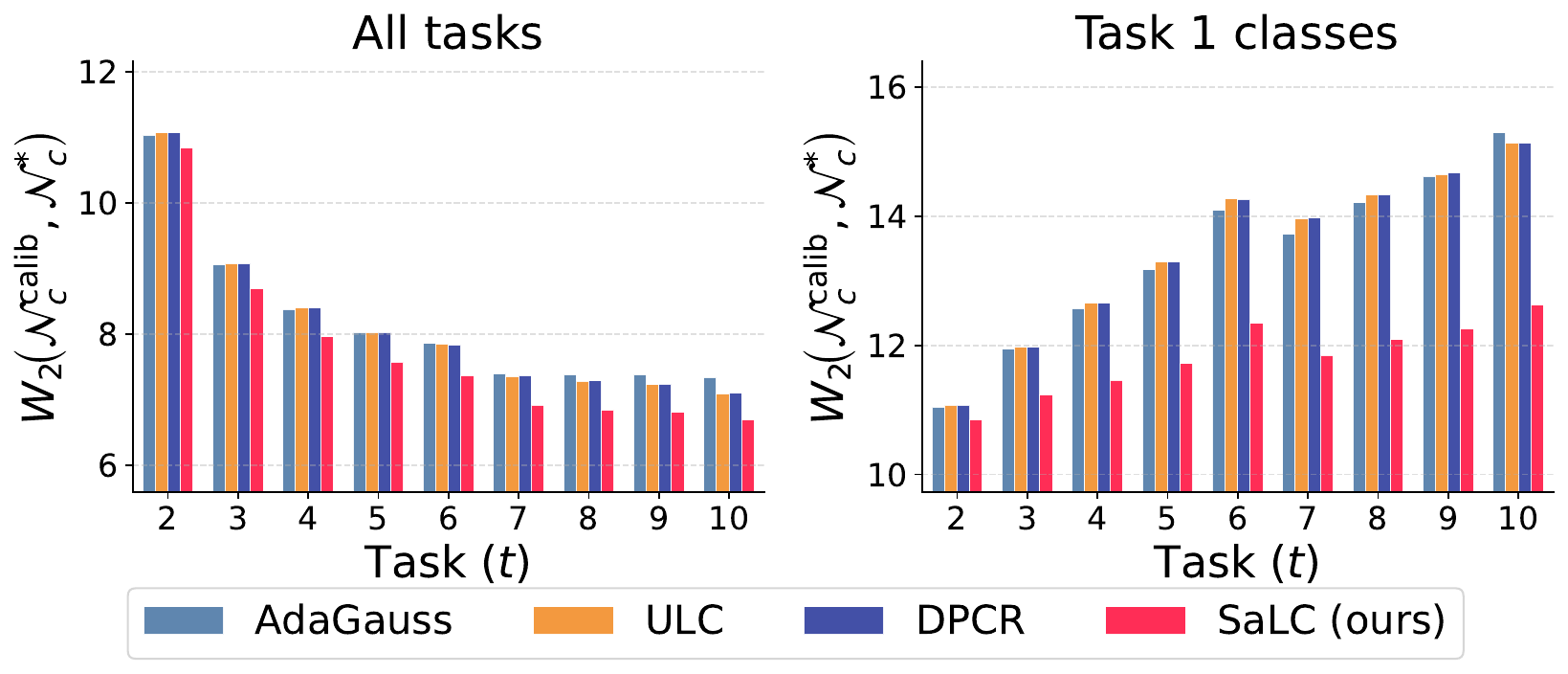}
  \caption{Calibration quality evaluation. We compare Wasserstein-2 ($W_2$) distance between calibrated and oracle prototypes {$\mathcal{N}^{*}_c$} under different calibration methods for \textit{(left)} all classes and \textit{(right)} task $t=1$ classes.}
  \label{fig:calibration_variants}
\end{figure}

\subsubsection{Effectiveness of SaLC}
Figure~\ref{fig:calibration_variants} compares prototype-calibration quality for AdaGauss, unweighted linear calibration (ULC), DPCR's dual projection calibration, and SaLC. Although AdaGauss uses a two-layer MLP for calibration, its calibration quality is comparable to ULC. The strong performance of linear calibration can be attributed to its effective one-shot closed-form calibration, in contrast to the sampling-based calibration used in AdaGauss. Moreover, the results show that DPCR's dual projection calibration also performs comparably to ULC. Finally, SaLC produces better-calibrated prototypes by further reducing the distance between the calibrated prototypes and the oracle Gaussian distributions of the old classes, which is the empirical analogue of shrinking the calibration-distortion term in Proposition A.1, provided in the appendix. The time comparison in the appendix further shows that SaLC is more efficient, achieving a $57\times$ wall-clock speedup over AdaGauss.

\subsubsection{Impact of OCR}
\begin{figure}[ht]
  \centering
  \includegraphics[width=\linewidth]{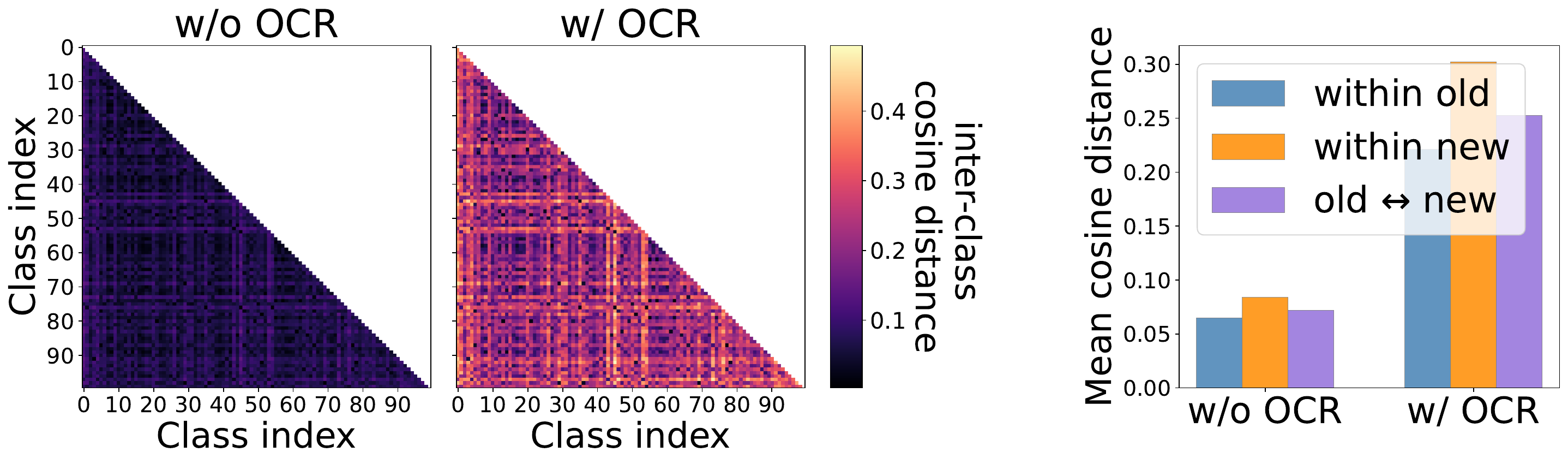}
  \caption{Impact of OCR on inter-class mean cosine distance on CIFAR100 ($T=10$).
  }
  \label{fig:ols_class_repulsion_loss}
\end{figure}

To evaluate the effect of old-class repulsion on feature geometry, we analyze the class-mean separation using the pairwise cosine distances between oracle class-mean features at the end of training. Figure \ref{fig:ols_class_repulsion_loss} shows that the OCR loss increases the inter-class mean angular distances, indicating improved feature separation among old and new classes. The results show that OCR prevents new-task features from drifting toward old-class prototype regions. This is consistent with Proposition~\ref{proposition:ocr_inter_cls_gap} in terms of decreasing OCR increases a lower bound on the minimum old--new class separation.

\section{Conclusion and Limitations}
\label{sec:conclusion_limitations}
We presented a unified cold-start EFCIL framework that mitigates old--new feature interference and prototype drift. To address representation interference, we propose DCAL, which applies cross-task anchored contrastive learning in a decoupled embedding space, together with OCR, which further enhances old--new feature separation. To address prototype drift, we introduce SaLC, a closed-form, class-specific, similarity-weighted calibrator that subsumes existing linear and translation-only calibrators as special cases. Across standard benchmarks, the proposed framework achieves consistent performance improvements under the challenging cold-start protocol. Additional experiments in the appendix further show that our method remains effective under warm- and intermediate-start protocols, achieving superior or competitive performance across the evaluated settings.

\paragraph{Limitations} DCAL introduces additional computational cost due to the augmented view. This overhead is partly offset by SaLC’s closed-form calibration.
\newpage

\section*{Acknowledgments}
This work is supported by the National Institutes of Health (NIH) under Grant No. R35GM156653. We acknowledge Research Computing \cite{rit_rc} for the computational resources.

\bibliography{aaai2027}

@String(CVPR  = {IEEE Conf. Comput. Vis. Pattern Recog.})

@String(ICCV  = {Int. Conf. Comput. Vis.})

@String(NeurIPS = {Adv. Neural Inform. Process. Syst.})

@String(ICML  = {Int. Conf. Mach. Learn.})

@String(AAAI  = {AAAI})

@String(CVPR  = {CVPR})

@String(ICCV  = {ICCV})

@String(NeurIPS = {NeurIPS})

@String(ICML  = {ICML})

@article{mccloskey_catastrophic_interference_1989,
title = "Catastrophic Interference in Connectionist Networks: The Sequential Learning Problem",
author = "Michael McCloskey and Cohen, {Neal J.}",
year = "1989",
month = jan,
day = "1",
doi = "10.1016/S0079-7421(08)60536-8",
language = "English (US)",
volume = "24",
pages = "109--165",
journal = "Psychology of Learning and Motivation - Advances in Research and Theory",
issn = "0079-7421",
publisher = "Academic Press Inc.",
number = "C",
}

@inproceedings{wang_2025_dcnet,
  title     = {On the Discrimination and Consistency for Exemplar-Free Class Incremental Learning},
  author    = {Wang, Tianqi and Guo, Jingcai and Li, Depeng and Chen, Zhi},
  booktitle = {Proceedings of the Thirty-Fourth International Joint Conference on
               Artificial Intelligence, {IJCAI-25}},
  publisher = {International Joint Conferences on Artificial Intelligence Organization},
  editor    = {James Kwok},
  pages     = {6424--6432},
  year      = {2025},
  month     = {8},
  note      = {Main Track},
  doi       = {10.24963/ijcai.2025/715},
  url       = {https://doi.org/10.24963/ijcai.2025/715},
}

@InProceedings{Xu_2026_dulep,
    author    = {Xu, Fankang and Jin, Lu and Sun, Yanpeng and Xuan, Shiyu and Li, Zechao},
    title     = {Dual-Estimator: Decoupling Global and Local Semantic Shift for Drift Compensation in Class-Incremental Learning},
    booktitle = {Proceedings of the IEEE/CVF Conference on Computer Vision and Pattern Recognition (CVPR)},
    month     = {June},
    year      = {2026},
    pages     = {10799-10809}
}

@misc{rit_rc,
  doi = {10.34788/0S3G-QD15},
  url = {https://www.rit.edu/researchcomputing/},
  author    = {{Rochester Institute of Technology}},
  title = {Research Computing Services},
  publisher = {Rochester Institute of Technology},
  year = {2026}
}

@article{
kirkpatrick_ewc_2017,
author = {James Kirkpatrick  and Razvan Pascanu  and Neil Rabinowitz  and Joel Veness  and Guillaume Desjardins  and Andrei A. Rusu  and Kieran Milan  and John Quan  and Tiago Ramalho  and Agnieszka Grabska-Barwinska  and Demis Hassabis  and Claudia Clopath  and Dharshan Kumaran  and Raia Hadsell },
title = {Overcoming catastrophic forgetting in neural networks},
journal = {Proceedings of the National Academy of Sciences},
volume = {114},
number = {13},
pages = {3521-3526},
year = {2017},
doi = {10.1073/pnas.1611835114},
URL = {https://www.pnas.org/doi/abs/10.1073/pnas.1611835114},
eprint = {https://www.pnas.org/doi/pdf/10.1073/pnas.1611835114},
}

@article{chaudhry_episodicmemories_2019,
  title={On tiny episodic memories in continual learning},
  author={Chaudhry, Arslan and Rohrbach, Marcus and Elhoseiny, Mohamed and Ajanthan, Thalaiyasingam and Dokania, Puneet K and Torr, Philip HS and Ranzato, Marc'Aurelio},
  journal={arXiv preprint arXiv:1902.10486},
  year={2019}
}

@article{li_lwf_2017,
  title={Learning without forgetting},
  author={Li, Zhizhong and Hoiem, Derek},
  journal={IEEE transactions on pattern analysis and machine intelligence},
  volume={40},
  number={12},
  pages={2935--2947},
  year={2017},
  publisher={IEEE}
}

@inproceedings{shi_prl_2024,
    title={Prospective Representation Learning for Non-Exemplar Class-Incremental Learning},
    author={Wuxuan Shi and Mang Ye},
    booktitle={The Thirty-eighth Annual Conference on Neural Information Processing Systems},
    year={2024},
    url={https://openreview.net/forum?id=ZtDARpmbun}
}

@inproceedings{shi_praaka_2023,
  title={Prototype reminiscence and augmented asymmetric knowledge aggregation for non-exemplar class-incremental learning},
  author={Shi, Wuxuan and Ye, Mang},
  booktitle={Proceedings of the IEEE/CVF international conference on computer vision},
  pages={1772--1781},
  year={2023}
}

@inproceedings{gomezvilla_ldc_2024, 
    title={Exemplar-free Continual Representation Learning via Learnable Drift Compensation}, 
    author={Gomez-Villa, Alex and Goswami, Dipam and Wang, Kai and Bagdanov Andrew and 
            Twardowski, Bartlomiej  and van de Weijer, Joost},
    booktitle={European Conference on Computer Vision}, 
    year={2024}
}

@inproceedings{zhu_SSRE_2022,
	address = {New Orleans, LA, USA},
	title = {Self-{Sustaining} {Representation} {Expansion} for {Non}-{Exemplar} {Class}-{Incremental} {Learning}},
	copyright = {https://doi.org/10.15223/policy-029},
	isbn = {978-1-66546-946-3},
	url = {https://ieeexplore.ieee.org/document/9878763/},
	doi = {10.1109/CVPR52688.2022.00908},
	language = {en},
	urldate = {2024-12-06},
	booktitle = {2022 {IEEE}/{CVF} {Conference} on {Computer} {Vision} and {Pattern} {Recognition} ({CVPR})},
	publisher = {IEEE},
	author = {Zhu, Kai and Zhai, Wei and Cao, Yang and Luo, Jiebo and Zha, Zheng-Jun},
	month = jun,
	year = {2022},
	pages = {9286--9295},
}

@inproceedings{magistri_EFC_2024,
    title={Elastic Feature Consolidation For Cold Start Exemplar-Free Incremental Learning},
    author={Simone Magistri and Tomaso Trinci and Albin Soutif and Joost van de Weijer and Andrew D. Bagdanov},
    booktitle={The Twelfth International Conference on Learning Representations},
    year={2024},
    url={https://openreview.net/forum?id=7D9X2cFnt1}
}

@inproceedings{goswami_fecam_2023,
  title={FeCAM: Exploiting the Heterogeneity of Class Distributions in Exemplar-Free Continual Learning}, 
  author={Dipam Goswami and Yuyang Liu and Bartłomiej Twardowski and Joost van de Weijer},
  booktitle={Advances in Neural Information Processing Systems (NeurIPS)},
  year={2023}
}

@inproceedings{
    rypesc_adagauss_2024,
    title={Task-recency bias strikes back: Adapting covariances in Exemplar-Free Class Incremental Learning},
    author={Grzegorz Rype{\'s}{\'c} and Sebastian Cygert and Tomasz Trzcinski and Bart{\l}omiej Twardowski},
    booktitle={The Thirty-eighth Annual Conference on Neural Information Processing Systems},
    year={2024},
    url={https://openreview.net/forum?id=5H4l37IsZ8}
}

@article{zhuang_dsal_2024,
	title = {{DS}-{AL}: {A} {Dual}-{Stream} {Analytic} {Learning} for {Exemplar}-{Free} {Class}-{Incremental} {Learning}},
	volume = {38},
	copyright = {Copyright (c) 2024 Association for the Advancement of Artificial Intelligence},
	issn = {2374-3468},
	shorttitle = {{DS}-{AL}},
	url = {https://ojs.aaai.org/index.php/AAAI/article/view/29670},
	doi = {10.1609/aaai.v38i15.29670},
	language = {en},
	number = {15},
	urldate = {2024-12-06},
	journal = {Proceedings of the AAAI Conference on Artificial Intelligence},
	author = {Zhuang, Huiping and He, Run and Tong, Kai and Zeng, Ziqian and Chen, Cen and Lin, Zhiping},
	month = mar,
	year = {2024},
	pages = {17237--17244},
}

@InProceedings{Li_FCS_2024,
    author    = {Li, Qiwei and Peng, Yuxin and Zhou, Jiahuan},
    title     = {FCS: Feature Calibration and Separation for Non-Exemplar Class Incremental Learning},
    booktitle = {Proceedings of the IEEE/CVF Conference on Computer Vision and Pattern Recognition (CVPR)},
    month     = {June},
    year      = {2024},
    pages     = {28495-28504}
}

@InProceedings{asadi_prd_2023,
  title = 	 {Prototype-Sample Relation Distillation: Towards Replay-Free Continual Learning},
  author =       {Asadi, Nader and Davari, Mohammadreza and Mudur, Sudhir and Aljundi, Rahaf and Belilovsky, Eugene},
  booktitle = 	 {Proceedings of the 40th International Conference on Machine Learning},
  pages = 	 {1093--1106},
  year = 	 {2023},
  editor = 	 {Krause, Andreas and Brunskill, Emma and Cho, Kyunghyun and Engelhardt, Barbara and Sabato, Sivan and Scarlett, Jonathan},
  volume = 	 {202},
  series = 	 {Proceedings of Machine Learning Research},
  month = 	 {23--29 Jul},
  publisher =    {PMLR},
  url = 	 {https://proceedings.mlr.press/v202/asadi23a.html}
}

@inproceedings{
    wang2023teen,
    title={Few-Shot Class-Incremental Learning via Training-Free Prototype Calibration},
    author={Wang, Qi-Wei and Zhou, Da-Wei and Zhang, Yi-Kai and Zhan, De-Chuan and Ye, Han-Jia},
    booktitle={NeurIPS},
    year={2023}
}

@INPROCEEDINGS{yu_sdc_2020,
  author={Yu, Lu and Twardowski, Bartłomiej and Liu, Xialei and Herranz, Luis and Wang, Kai and Cheng, Yongmei and Jui, Shangling and van de Weijer, Joost},
  booktitle={2020 IEEE/CVF Conference on Computer Vision and Pattern Recognition (CVPR)}, 
  title={Semantic Drift Compensation for Class-Incremental Learning}, 
  year={2020},
  volume={},
  number={},
  pages={6980-6989},
  doi={10.1109/CVPR42600.2020.00701}}

@article{zhu_il2a_2021,
  title={Class-Incremental Learning via Dual Augmentation},
  author={Zhu, Fei and Cheng, Zhen and Zhang, Xu-Yao and Liu, Cheng-lin},
  journal={Advances in Neural Information Processing Systems},
  volume={34},
  pages={14306--14318},
  year={2021}
}

@InProceedings{zhu_pass_2021,
    author    = {Zhu, Fei and Zhang, Xu-Yao and Wang, Chuang and Yin, Fei and Liu, Cheng-Lin},
    title     = {Prototype Augmentation and Self-Supervision for Incremental Learning},
    booktitle = {Proceedings of the IEEE/CVF Conference on Computer Vision and Pattern Recognition (CVPR)},
    month     = {June},
    year      = {2021},
    pages     = {5871-5880}
}

@techreport{krizhevsky_cifar_2009,
    author = {Alex Krizhevsky},
    title = {Learning multiple layers of features from tiny images},
    institution = {University of Toronto},
    year = {2009}
}

@article{le_tiny_2015,
  title={Tiny imagenet visual recognition challenge},
  author={Le, Ya and Yang, Xuan},
  journal={CS 231N},
  volume={7},
  number={7},
  pages={3},
  year={2015}
}

@article{russakovsky_imagenet_2015,
  title={Imagenet large scale visual recognition challenge},
  author={Russakovsky, Olga and Deng, Jia and Su, Hao and Krause, Jonathan and Satheesh, Sanjeev and Ma, Sean and Huang, Zhiheng and Karpathy, Andrej and Khosla, Aditya and Bernstein, Michael and others},
  journal={International journal of computer vision},
  volume={115},
  pages={211--252},
  year={2015},
  publisher={Springer}
}

@InProceedings{he_resnet_2016,
author = {He, Kaiming and Zhang, Xiangyu and Ren, Shaoqing and Sun, Jian},
title = {Deep Residual Learning for Image Recognition},
booktitle = {Proceedings of the IEEE Conference on Computer Vision and Pattern Recognition (CVPR)},
month = {June},
year = {2016}
}

@InProceedings{petit_fetril_2023,
    author    = {Petit, Gr\'egoire and Popescu, Adrian and Schindler, Hugo and Picard, David and Delezoide, Bertrand},
    title     = {FeTrIL: Feature Translation for Exemplar-Free Class-Incremental Learning},
    booktitle = {Proceedings of the IEEE/CVF Winter Conference on Applications of Computer Vision (WACV)},
    month     = {January},
    year      = {2023},
    pages     = {3911-3920}
}

@article{hendrycks_gelu_2016,
  title={Gaussian error linear units (gelus)},
  author={Hendrycks, Dan and Gimpel, Kevin},
  journal={arXiv preprint arXiv:1606.08415},
  year={2016}
}

@inproceedings{malepathirana_napa-vq_2023,
    address = {Paris, France},
    title = {{NAPA}-{VQ}: {Neighborhood} {Aware} {Prototype} {Augmentation} with {Vector} {Quantization} for {Continual} {Learning}},
    copyright = {https://doi.org/10.15223/policy-029},
    isbn = {9798350307184},
    shorttitle = {{NAPA}-{VQ}},
    url = {https://ieeexplore.ieee.org/document/10376781/},
    doi = {10.1109/ICCV51070.2023.01072},
    language = {en},
    urldate = {2024-12-09},
    booktitle = {2023 {IEEE}/{CVF} {International} {Conference} on {Computer} {Vision} ({ICCV})},
    publisher = {IEEE},
    author = {Malepathirana, Tamasha and others},
    month = oct,
    year = {2023},
    pages = {11640--11650},
}

@inproceedings{lee_sla_2020,
  title={Self-supervised label augmentation via input transformations},
  author={Lee, Hankook and Hwang, Sung Ju and Shin, Jinwoo},
  booktitle={International Conference on Machine Learning},
  pages={5714--5724},
  year={2020},
  organization={PMLR}
}

@inproceedings{ioffe_batchnorm_2015,
author = {Ioffe, Sergey and Szegedy, Christian},
title = {Batch normalization: accelerating deep network training by reducing internal covariate shift},
year = {2015},
publisher = {JMLR.org},
booktitle = {Proceedings of the 32nd International Conference on International Conference on Machine Learning - Volume 37},
pages = {448–456},
numpages = {9},
location = {Lille, France},
series = {ICML'15}
}

@inproceedings{chen_simclr_2020,
author = {Chen, Ting and Kornblith, Simon and Norouzi, Mohammad and Hinton, Geoffrey},
title = {A simple framework for contrastive learning of visual representations},
year = {2020},
publisher = {JMLR.org},
booktitle = {Proceedings of the 37th International Conference on Machine Learning},
articleno = {149},
numpages = {11},
series = {ICML'20}
}

@InProceedings{zbontar_barlow_twins_2021,
  title = 	 {Barlow Twins: Self-Supervised Learning via Redundancy Reduction},
  author =       {Zbontar, Jure and Jing, Li and Misra, Ishan and LeCun, Yann and Deny, Stephane},
  booktitle = 	 {Proceedings of the 38th International Conference on Machine Learning},
  pages = 	 {12310--12320},
  year = 	 {2021},
  editor = 	 {Meila, Marina and Zhang, Tong},
  volume = 	 {139},
  series = 	 {Proceedings of Machine Learning Research},
  month = 	 {18--24 Jul},
  publisher =    {PMLR},
  url = 	 {https://proceedings.mlr.press/v139/zbontar21a.html},
}

@inproceedings{ouyang_projectionhead-infobottleneck_2025,
    title={Projection Head is Secretly an Information Bottleneck},
    author={Zhuo Ouyang and Kaiwen Hu and Qi Zhang and Yifei Wang and Yisen Wang},
    booktitle={The Thirteenth International Conference on Learning Representations},
    year={2025},
    url={https://openreview.net/forum?id=L0evcuybH5}
}

@inproceedings{ma_decipherprojhead_2024,
  title     = {Deciphering the Projection Head: Representation Evaluation Self-supervised Learning},
  author    = {Ma, Jiajun and Hu, Tianyang and Wang, Wenjia},
  booktitle = {Proceedings of the Thirty-Third International Joint Conference on
               Artificial Intelligence, {IJCAI-24}},
  publisher = {International Joint Conferences on Artificial Intelligence Organization},
  editor    = {Kate Larson},
  pages     = {4724--4732},
  year      = {2024},
  month     = {8},
  note      = {Main Track},
  doi       = {10.24963/ijcai.2024/522},
  url       = {https://doi.org/10.24963/ijcai.2024/522},
}

@inproceedings{xue_investigatingprojhead_2024,
    title={Investigating the Benefits of Projection Head for Representation Learning},
    author={Yihao Xue and Eric Gan and Jiayi Ni and Siddharth Joshi and Baharan Mirzasoleiman},
    booktitle={The Twelfth International Conference on Learning Representations},
    year={2024},
    url={https://openreview.net/forum?id=GgEAdqYPNA}
}

@InProceedings{he_dpcr_2025,
  title = 	 {Semantic Shift Estimation via Dual-Projection and Classifier Reconstruction for Exemplar-Free Class-Incremental Learning},
  author =       {He, Run and Fang, Di and Xu, Yicheng and Cui, Yawen and Li, Ming and Chen, Cen and Zeng, Ziqian and Zhuang, Huiping},
  booktitle = 	 {Proceedings of the 42nd International Conference on Machine Learning},
  pages = 	 {22392--22406},
  year = 	 {2025},
  editor = 	 {Singh, Aarti and Fazel, Maryam and Hsu, Daniel and Lacoste-Julien, Simon and Berkenkamp, Felix and Maharaj, Tegan and Wagstaff, Kiri and Zhu, Jerry},
  volume = 	 {267},
  series = 	 {Proceedings of Machine Learning Research},
  month = 	 {13--19 Jul},
  publisher =    {PMLR},
  url = 	 {https://proceedings.mlr.press/v267/he25d.html}
}

@inproceedings{morteza_ProvableOODGEM_2021,
  title={Provable guarantees for understanding out-of-distribution detection},
  author={Morteza, Peyman and Li, Yixuan},
  booktitle={Proceedings of the AAAI Conference on Artificial Intelligence},
  volume={36},
  pages={7831--7840},
  year={2022}
}

@inproceedings{tong_mpi_2025,
title={Model Inversion with Layer-Specific Modeling and Alignment for Data-Free Continual Learning},
author={Ruilin Tong and Haodong Lu and Yuhang Liu and Dong Gong},
booktitle={The Thirty-ninth Annual Conference on Neural Information Processing Systems},
year={2025},
url={https://openreview.net/forum?id=yruGxKsZyH}
}

@inproceedings{
    hu_clover_2025,
    title={Confusion-Driven Self-Supervised Progressively Weighted Ensemble Learning for Non-Exemplar Class Incremental Learning},
    author={Kai Hu and Zhang Yu and Yuan Zhang and Zhineng Chen and Xieping Gao},
    booktitle={The Thirty-ninth Annual Conference on Neural Information Processing Systems},
    year={2025},
    url={https://openreview.net/forum?id=yflq8Bhjrw}
}

@article{
kong_yooop_2025,
title={YoooP: You Only Optimize One Prototype per Class for Non-Exemplar Incremental Learning},
author={Jiangtao Kong and Zhenyu Zong and Tianyi Zhou and Huajie Shao},
journal={Transactions on Machine Learning Research},
issn={2835-8856},
year={2025},
url={https://openreview.net/forum?id=FYe66NLDkO},
note={}
}

@INPROCEEDINGS{caron_vit_2021,
  author={Caron, Mathilde and Touvron, Hugo and Misra, Ishan and Jegou, Hervé and Mairal, Julien and Bojanowski, Piotr and Joulin, Armand},
  booktitle={2021 IEEE/CVF International Conference on Computer Vision (ICCV)}, 
  title={Emerging Properties in Self-Supervised Vision Transformers}, 
  year={2021},
  volume={},
  number={},
  pages={9630-9640},
  doi={10.1109/ICCV48922.2021.00951}}

@inproceedings{wang_polo_2023,
author = {Wang, Shaokun and Shi, Weiwei and He, Yuhang and Yu, Yifan and Gong, Yihong},
title = {Non-Exemplar Class-Incremental Learning via Adaptive Old Class Reconstruction},
year = {2023},
isbn = {9798400701085},
publisher = {Association for Computing Machinery},
address = {New York, NY, USA},
url = {https://doi.org/10.1145/3581783.3611926},
doi = {10.1145/3581783.3611926},
booktitle = {Proceedings of the 31st ACM International Conference on Multimedia},
pages = {4524–4534},
numpages = {11},
location = {Ottawa ON, Canada},
series = {MM '23}
}

@inproceedings{
chaudhry2026project_head_geometry,
title={The Geometry of Projection Heads: Conditioning, Invariance, and Collapse},
author={Faris Chaudhry},
booktitle={Forty-third International Conference on Machine Learning},
year={2026},
url={https://openreview.net/forum?id=y4uR1LFClc}
}

@inproceedings{snell_protonet_2017,
author = {Snell, Jake and Swersky, Kevin and Zemel, Richard},
title = {Prototypical networks for few-shot learning},
year = {2017},
isbn = {9781510860964},
publisher = {Curran Associates Inc.},
address = {Red Hook, NY, USA},
booktitle = {Proceedings of the 31st International Conference on Neural Information Processing Systems},
pages = {4080–4090},
numpages = {11},
location = {Long Beach, California, USA},
series = {NIPS'17}
}

@inproceedings{
wu2025macil,
title={Navigating Semantic Drift in Task-Agnostic Class-Incremental Learning},
author={Fangwen Wu and Lechao Cheng and Shengeng Tang and Xiaofeng Zhu and Chaowei Fang and Dingwen Zhang and Meng Wang},
booktitle={Forty-second International Conference on Machine Learning},
year={2025},
url={https://openreview.net/forum?id=M6L7Eaw9BW}
}

@inproceedings{xu2026revisiting,
  title={Revisiting Prototype Rehearsal for Exemplar-Free Continual Learning: Manifold-Aware Boundary Sampling with Adaptive Class-Balanced Loss},
  author={Xu, Hongye and Krawczyk, Bartosz},
  booktitle={Proceedings of the IEEE/CVF Conference on Computer Vision and Pattern Recognition},
  pages={7852--7861},
  year={2026}
}

@article{van2008tsne,
  title={Visualizing data using t-SNE.},
  author={Van der Maaten, Laurens and Hinton, Geoffrey},
  journal={Journal of machine learning research},
  volume={9},
  number={11},
  year={2008}
}

@article{rousseeuw1987silhouettes,
  title={Silhouettes: a graphical aid to the interpretation and validation of cluster analysis},
  author={Rousseeuw, Peter J},
  journal={Journal of computational and applied mathematics},
  volume={20},
  pages={53--65},
  year={1987},
  publisher={Elsevier}
}
\newpage

\begin{table*}[ht]
\centering
\caption{Summary of the main notation used throughout the paper.}
\label{tab:notation}
\renewcommand{\arraystretch}{1.1}
\setlength{\tabcolsep}{5pt}
\begin{tabularx}{\textwidth}{@{}p{0.18\textwidth}X@{}}
\toprule
\textbf{Symbol} & \textbf{Description} \\
\midrule

\(T\), \(t\)
& Total number of tasks and new task index. \\

\(\mathcal{D}_t\)
& Training dataset available at task \(t\). \\

\(\mathcal{C}_t\)
& Set of classes introduced at task \(t\). \\

\(\mathcal{C}_{1:t}
=\bigcup_{k=1}^{t}\mathcal{C}_k\)
& Set of all classes observed up to task \(t\). \\

\(f_{\theta_t}\), \(f_{\theta_{t-1}}\)
& Current and old feature extractors, respectively. \\

\(\mathcal{P}_{\phi}\)
& Trainable decoupler mapping classification features to the DCAL embedding
space. \\

\(\mathbf{z}_{t,i}
=f_{\theta_t}(\mathbf{x}_i)\)
& Classification feature of sample \(i\) produced by the current feature extractor. \\

\(\mathbf{z}_{t-1,i}
=f_{\theta_{t-1}}(\mathbf{x}_i)\)
& Feature of sample \(i\) produced by the old feature extractor. \\

\(\mathbf{u}_{t,i}
=\mathcal{P}_{\phi}(\mathbf{z}_{t,i})\)
& Embedding of sample \(i\) used by the DCAL objective. \\

\((\boldsymbol{\mu}_c,\boldsymbol{\Sigma}_c)\)
& Stored Gaussian mean and covariance of class \(c\). \\

\(s_c(\mathbf{x})\)
& Mahalanobis distance between the feature of \(\mathbf{x}\) and the stored
Gaussian prototype of class \(c\). \\

\(\mathcal{L}_{\rm Cls}\)
& Current task's classification loss, \(\mathcal{L}_{\rm Cls} = \mathcal{L}_{\rm CE} + \mathcal{L}_{\rm AC} \), where \( \mathcal{L}_{\rm AC} \) is anti-collapse loss from AdaGauss.\\

\(\mathcal{L}_{\rm KD}\)
& Feature-distillation loss between current and old extractors, $\Loss_\text{KD} = \underset{(\mathbf{x}_i, y_i) \sim \data_t}{\E} \| f_{\theta_t} (\mathbf{x}) - f_{\theta_{t-1}} (\mathbf{x})\|_2^2$. \\

\(\mathcal{L}_{\rm DCAL}\)
& Decoupled cross-task anchored contrastive loss. \\

\(\mathcal{L}_{\rm OCR}\)
& Old-class repulsion loss in the classification space. \\

\(\omega_i^{(c)}\)
& Similarity weight of new-task sample \(i\) for old class \(c\). \\

\(\mathcal{F}_{t-1}\), \(\mathcal{F}_t\)
& Stacked new-task features obtained from the previous-task and current/new feature extractors, respectively. \\

\(\mathcal{T}_c(\mathbf{z})
=\mathbf{A}_c\mathbf{z}+\mathbf{b}_c\)
& Class-specific affine SaLC calibrator for old class \(c\). \\

\(\mathbf{A}_c\), \(\mathbf{b}_c\)
& Linear transformation matrix and translation vector of the class-specific
calibrator. \(\mathbf{W}_c =[ \mathbf{A}_c \ \mathbf{b}_c ]\).  \\

\bottomrule
\end{tabularx}
\end{table*}

This appendix provides supplementary material supporting the main paper. It includes notation, additional theoretical analysis and proofs, a generalized view of prototype calibration, the complete training and calibration procedure, complexity analysis, and extended experimental results, including additional protocols, extended ablations, and detailed benchmark comparisons.


\section{Notation} \label{sec:notation} Table~\ref{tab:notation} summarizes the principal notation used throughout the paper. Symbols that are specific to a single equation or subsection are defined locally when introduced.

\section{Theoretical Analysis}
\label{appndx:ocr_inter_cls_gap_proof}
This section provides the theoretical justification for the proposed framework. We first analyze the disagreement between the deployed classifier and an oracle classifier defined in the new feature space, showing that prediction mismatch is governed by two factors: limited class separation and calibration-induced score distortion. This result connects the two central challenges of evolving-feature extractor EFCIL, old–new feature interference and prototype drift, to the design of our method. We then provide the proofs for the two propositions introduced in the main paper. We prove that minimizing the shifted OCR loss promotes greater Mahalanobis separation between new-class features and old-class prototypes. Finally, we establish an importance-weighted interpretation of the proposed SaLC calibration weights, demonstrating that, under a shared local-transition assumption, they provide a proxy for the ideal old-class calibration risk.

\subsection{Disagreement Analysis under Feature Evolution and Prototype Drift}
Evolving-feature extractor EFCIL methods face two key challenges: old-new feature interference, and prototype drift. We make these precise through the lens of the deployed classifier. At inference, we predict with a Bayes classifier over the calibrated old-class Gaussian prototypes $(\boldsymbol{\mu}_c',\boldsymbol{\Sigma}_c')$; write $\hat s_c(\mathbf{z})$ for its per-class scores and $\hat h(\mathbf{z})=\arg\min_c \hat s_c(\mathbf{z})$ for its decision. The ideal reference is the \emph{oracle} classifier $h^\star$ that scores each old class from a Gaussian re-estimated directly in the new feature space $f_{\theta_t}$ from old data, which are unavailable in EFCIL, with scores $s^\star_c(\mathbf{z})$. Ideally, the deployed classifier should match the oracle's decisions; Proposition~\ref{proposition:disagreement} shows that limited class separation and calibration-induced score distortion can cause disagreement.

\begin{proposition}[\protect\parbox{0.75\columnwidth}{Disagreement bound under margin \ and calibration distortion}]
\label{proposition:disagreement}

Let $m^\star(\mathbf{z})=s^\star_{(2)}(\mathbf{z})-s^\star_{(1)}(\mathbf{z})$ be
the oracle margin (gap between the two smallest oracle scores), and let
$\Delta(\mathbf{z})=\max_c |\hat s_c(\mathbf{z})-s^\star_c(\mathbf{z})|$ be the
calibration-induced score distortion. Then
$\{\hat h(\mathbf{z})\neq h^\star(\mathbf{z})\}\subseteq
\{m^\star(\mathbf{z})\le 2\Delta(\mathbf{z})\}$, and for any $\varepsilon>0$,
\[
\Pr[\hat h(\mathbf{Z})\neq h^\star(\mathbf{Z})]
\;\le\;
\Pr[m^\star(\mathbf{Z})\le \varepsilon]
\;+\;
\frac{2\,\mathbb{E}[\Delta(\mathbf{Z})]}{\varepsilon}.
\]
\end{proposition}

The two terms correspond to the two challenges above, and each motivates one part of our design. The first term, $\Pr[m^\star(\mathbf{Z})\le\varepsilon]$, is the mass of test points near the oracle boundary; it is small when the classes are well separated. Our training objectives target this term: DCAL reduces interference in a decoupled embedding that shares the extractor $f_{\theta_t}$ while OCR repels new-task features from old-class prototypes and enlarges the minimum old-new Mahalanobis gap (Proposition 1). The second term, $2\,\mathbb{E}[\Delta(\mathbf{Z})]/\varepsilon$, is governed by the calibration distortion $\Delta$; it is small when the calibrated prototypes induce scores faithful to the oracle. SaLC targets this term with a class-specific calibrator whose objective is an importance-weighted proxy for the ideal old-class calibration risk (Proposition 2). The threshold $\varepsilon$ couples the two: a wider margin (OCR, DCAL) lets the classifier absorb larger distortion, while smaller distortion (SaLC) preserves oracle decisions even at thin margins. We now develop each component in turn.

\subsection{Proof of Proposition \ref{proposition:disagreement}}

We begin by showing that disagreement between the calibrated classifier and the oracle classifier can occur only when the oracle decision margin is small relative to the calibration-induced score distortion. The key idea is to compare the calibrated score of the predicted class with the oracle score of the true oracle minimizer, and then use the uniform distortion bound to show that a label switch requires the oracle margin to be at most twice the distortion. The probability bound follows by splitting this event at an arbitrary threshold \(\varepsilon\) and applying Markov's inequality to the distortion term.
\begin{proof}
Fix a feature vector \(\mathbf{z}\). Let
\[
    c^\star = h^\star(\mathbf{z})
    =
    \arg\min_c s_c^\star(\mathbf{z}),
    \qquad
    \hat c = \hat h(\mathbf{z})
    =
    \arg\min_c \hat s_c(\mathbf{z}).
\]
If \(\hat h(\mathbf{z}) \neq h^\star(\mathbf{z})\), then
\(\hat c \neq c^\star\) and, by optimality of \(\hat c\) under the calibrated
scores,
\[
    \hat s_{\hat c}(\mathbf{z})
    \le
    \hat s_{c^\star}(\mathbf{z}).
\]
By the definition of
\(\Delta(\mathbf{z})=\max_c|\hat s_c(\mathbf{z})-s_c^\star(\mathbf{z})|\), we have
\[
    s_{\hat c}^\star(\mathbf{z})
    \le
    \hat s_{\hat c}(\mathbf{z})+\Delta(\mathbf{z})
    \le
    \hat s_{c^\star}(\mathbf{z})+\Delta(\mathbf{z})
    \le
    s_{c^\star}^\star(\mathbf{z})+2\Delta(\mathbf{z}).
\]
Since \(c^\star\) is the oracle minimizer and \(\hat c\neq c^\star\), the oracle
margin satisfies
\[
    m^\star(\mathbf{z})
    =
    s_{(2)}^\star(\mathbf{z})-s_{(1)}^\star(\mathbf{z})
    \le
    s_{\hat c}^\star(\mathbf{z})-s_{c^\star}^\star(\mathbf{z})
    \le
    2\Delta(\mathbf{z}).
\]
Therefore,
\[
    \{\hat h(\mathbf{z})\neq h^\star(\mathbf{z})\}
    \subseteq
    \{m^\star(\mathbf{z})\le 2\Delta(\mathbf{z})\}.
\]

Taking probability over \(\mathbf{Z}\), we obtain
\[
    \Pr[\hat h(\mathbf{Z})\neq h^\star(\mathbf{Z})]
    \le
    \Pr[m^\star(\mathbf{Z})\le 2\Delta(\mathbf{Z})].
\]
For any \(\varepsilon>0\),
\[
    \{m^\star(\mathbf{Z})\le 2\Delta(\mathbf{Z})\}
    \subseteq
    \{m^\star(\mathbf{Z})\le \varepsilon\}
    \cup
    \{2\Delta(\mathbf{Z})\ge \varepsilon\}.
\]
Hence,
\[
\begin{aligned}
    \Pr[\hat h(\mathbf{Z})\neq h^\star(\mathbf{Z})]
    &\le
    \Pr[m^\star(\mathbf{Z})\le \varepsilon]
    +
    \Pr[2\Delta(\mathbf{Z})\ge \varepsilon] \\
    &\le
    \Pr[m^\star(\mathbf{Z})\le \varepsilon]
    +
    \frac{2\,\mathbb{E}[\Delta(\mathbf{Z})]}{\varepsilon},
\end{aligned}
\]
where the last step follows from Markov's inequality. This completes the proof.
\end{proof}

\subsection{Proofs of the Main-Paper Propositions}
\subsubsection{Proof of Proposition 1 (OCR)}

We begin by proving that the shifted old-class repulsion loss provides a lower-bound characterization of the minimum inter-class mean gap. The key idea is to express the OCR objective through a convex log-sum-exp function over Mahalanobis distances, apply Jensen's inequality, and then relate the expected distances to the squared Mahalanobis gaps between the new-class mean and old-class prototypes.

\begin{proof}
Define the vector of distances      
$\mathbf{s}(\mathbf{z}) = (s_1(\mathbf{z}),\dots,s_{|\mathcal{C}_{1:t-1}|}(\mathbf{z}))$ and the function
\[\phi(\mathbf{u}) := \log \sum_{c=1}^{|\mathcal{C}_{1:t-1}|} \exp(-u_c).\]
The old-class repulsion loss can be written as
\[
    \mathcal{L}_{\rm OCR}
    = \mathbb{E}_{\mathbf{z}} \big[\phi(\mathbf{s}(\mathbf{z}))\big].
\]
The function $\phi$ is convex because it is the composition of the  convex log-sum-exp function with an affine map. Hence, by Jensen's inequality,
\begin{equation}
\label{eq:jensen}
    \mathcal{L}_{\rm OCR}
    \;\ge\;
    \phi\!\left( \mathbb{E}_{\mathbf{z}}[\mathbf{s}(\mathbf{z})] \right)
    = \log \sum_{c = 1} ^{|\mathcal{C}_{1:t-1} |}
        \exp\!\left( -\mathbb{E}_{\mathbf{z}}[s_c(\mathbf{z})] \right).
\end{equation}

We now compute $\mathbb{E}_{\mathbf{z}}[s_c(\mathbf{z})]$ under 
$\mathbf{z}\sim\mathcal{N}(\boldsymbol{\mu}_{\mathrm{new}},\boldsymbol{\Sigma})$ and write
\[
    \mathbf{z}-\boldsymbol{\mu}_c
    = (\mathbf{z}-\boldsymbol{\mu}_{\mathrm{new}}) + (\boldsymbol{\mu}_{\mathrm{new}}-\boldsymbol{\mu}_c).
\]
Expanding the quadratic form gives
\[
\begin{aligned}
s_c(\mathbf{z})
&= (\mathbf{z}-\boldsymbol{\mu}_{\mathrm{new}})^\top
\boldsymbol{\Sigma}^{-1}
(\mathbf{z}-\boldsymbol{\mu}_{\mathrm{new}})  \\
&\quad + 2(\boldsymbol{\mu}_{\mathrm{new}}-\boldsymbol{\mu}_c)^\top
\boldsymbol{\Sigma}^{-1}
(\mathbf{z}-\boldsymbol{\mu}_{\mathrm{new}})
+ \Delta_c^2 .
\end{aligned}
\]
Taking expectation: the cross term vanishes because 
$\mathbb{E}[\mathbf{z}-\boldsymbol{\mu}_{\mathrm{new}}]=0$, and
\[
    \mathbb{E}\big[(\mathbf{z}-\boldsymbol{\mu}_{\mathrm{new}})^\top 
        \boldsymbol{\Sigma}^{-1}(\mathbf{z}-\boldsymbol{\mu}_{\mathrm{new}})\big]
    = \mathrm{tr}(\boldsymbol{\Sigma}^{-1}\boldsymbol{\Sigma}) = M.
\]
Thus
\begin{equation}
\label{eq:expected-di}
    \mathbb{E}_{\mathbf{z}}[s_c(\mathbf{z})] = M + \Delta_c^2.
\end{equation}

Substituting Equation (\ref{eq:expected-di}) into Equation (\ref{eq:jensen}) and using the definition of $\mathcal{L}_{\rm OCR}'$ yields
\begin{equation}
\label{eq:lower1}
    \mathcal{L}_{\rm OCR}'
    \;\ge\;
    \log\sum_{c=1}^{|\mathcal{C}_{1:t-1}|} \exp(-\Delta_c^2).
\end{equation}

Since $\exp(-\Delta_c^2)$ is positive and decreasing in $\Delta_c^2$,
\[
\sum_{c=1}^{|\mathcal{C}_{1:t-1}|}
\exp\!\left(-\Delta_c^2\right)
\geq
\exp\!\left(-\Delta_{\min}^2\right),
\]
and therefore
\begin{equation}
\label{eq:lower2}
    \log\sum_{c=1}^{|\mathcal{C}_{1:t-1}|} \exp(-\Delta_c^2)
    \;\ge\;
    -\Delta_{\min}^2.
\end{equation}

Combining Equations (\ref{eq:lower1}) and (\ref{eq:lower2}),
\[
    \Delta_{\min}^2
    \;\ge\;
    \;-\; \mathcal{L}_{\rm OCR}'.
\]
This completes the proof.
\end{proof}

\

\subsubsection{Proof of Proposition 2 (SaLC)}
We next justify the SaLC weighting scheme from an importance-sampling perspective. Specifically, we show that the ideal calibration risk for an old class can be rewritten as an expectation over current-task feature transitions using a density ratio between the old-class distribution and the current-task distribution. Under a local uniformity approximation for the current-task density near each old-class prototype, this density ratio reduces to the normalized Gaussian likelihood used by the SaLC weights.
\begin{proof}
Define the pointwise calibration loss
\[
    \ell_{\mathcal{T}_c}
    \left(
        \mathbf{z}_t,
        \mathbf{z}_{t-1}
    \right)
    \coloneqq
    \left\|
        \mathbf{z}_t
        -
        \mathcal{T}_c(\mathbf{z}_{t-1})
    \right\|_2^2.
\]
Assume that this loss is integrable under the distributions considered below. By the definition of the ideal old-class calibration risk,

\begin{equation}
\begin{aligned}
\mathcal{R}_c(\mathcal{T}_c)
&= \int p_c(\mathbf{z}_{t-1})
   \int \ell_{\mathcal{T}_c}
   \bigl(\mathbf{z}_t,\mathbf{z}_{t-1}\bigr) \\
&\qquad {}\times
   P_c\bigl(\mathbf{z}_t \mid \mathbf{z}_{t-1}\bigr)
   \, d\mathbf{z}_t
   \, d\mathbf{z}_{t-1}.
\end{aligned} \nonumber
\label{eq:salc_proof_ols_risk}
\end{equation}
By the shared local-transition assumption,
\[
    P_c
    \left(
        \mathbf{z}_t
        \mid
        \mathbf{z}_{t-1}
    \right)
    =
    Q_t
    \left(
        \mathbf{z}_t
        \mid
        \mathbf{z}_{t-1}
    \right),
\]
and hence

\begin{equation}
\begin{aligned}
\mathcal{R}_c(\mathcal{T}_c)
&= \int p_c(\mathbf{z}_{t-1})
   \int \ell_{\mathcal{T}_c}
   \bigl(\mathbf{z}_t,\mathbf{z}_{t-1}\bigr) \\
&\qquad {}\times
   Q_t\bigl(\mathbf{z}_t \mid \mathbf{z}_{t-1}\bigr)
   \, d\mathbf{z}_t
   \, d\mathbf{z}_{t-1}.
\end{aligned}
\label{eq:salc_proof_shares_transition}
\end{equation}
Since \(p_c \ll q_t\) in the region of interest, the density ratio
\[
    \frac{p_c(\mathbf{z}_{t-1})}
         {q_t(\mathbf{z}_{t-1})}
\]
is well defined wherever \(p_c(\mathbf{z}_{t-1})>0\). Multiplying and dividing the integrand in Equation (\ref{eq:salc_proof_shares_transition}) by \(q_t(\mathbf{z}_{t-1})\) gives

\begin{equation}
\begin{aligned}
\mathcal{R}_c(\mathcal{T}_c)
&= \int q_t(\mathbf{z}_{t-1})
   \int
   \frac{p_c(\mathbf{z}_{t-1})}
        {q_t(\mathbf{z}_{t-1})}
   \ell_{\mathcal{T}_c}
   \bigl(\mathbf{z}_t,\mathbf{z}_{t-1}\bigr) \\
&\qquad {}\times
   Q_t\bigl(\mathbf{z}_t \mid \mathbf{z}_{t-1}\bigr)
   \, d\mathbf{z}_t
   \, d\mathbf{z}_{t-1} \\
&= \mathbb{E}_{\mathbf{z}_{t-1}\sim q_t}
   \mathbb{E}_{\mathbf{z}_t\mid\mathbf{z}_{t-1}}
   \Biggl[
   \frac{p_c(\mathbf{z}_{t-1})}
        {q_t(\mathbf{z}_{t-1})}
   \bigl\|
      \mathbf{z}_t
      - \mathcal{T}_c(\mathbf{z}_{t-1})
   \bigr\|_2^2
   \Biggr].
\end{aligned}
\label{eq:salc_proof_importance_risk}
\end{equation}

where the inner expectation is taken with respect to \(Q_t(\mathbf{z}_t\mid\mathbf{z}_{t-1})\). This establishes the importance-weighted representation of the ideal old-class calibration risk.

For the paired current-task features
\[
    \left\{
        \left(
            \mathbf{z}_{t-1,i},
            \mathbf{z}_{t,i}
        \right)
    \right\}_{i=1}^{|\mathcal{D}_t|},
\]
the exact self-normalized importance weights corresponding to Equation~(\ref{eq:salc_proof_importance_risk}) are
\begin{equation}
    \widetilde{\omega}_i^{(c)}
    =
    \frac{
        \dfrac{
            p_c(\mathbf{z}_{t-1,i})
        }{
            q_t(\mathbf{z}_{t-1,i})
        }
    }{
        \displaystyle
        \sum_{j=1}^{|\mathcal{D}_t|}
        \dfrac{
            p_c(\mathbf{z}_{t-1,j})
        }{
            q_t(\mathbf{z}_{t-1,j})
        }
    }. \nonumber
    \label{eq:salc_exact_importance_weights}
\end{equation}
Suppose that \(q_t\) is approximately constant in a neighborhood of \(\boldsymbol{\mu}_c\) containing the region of non-negligible mass under \(p_c\). That is, for some constant \(\kappa_c>0\),
\[
    q_t(\mathbf{z}_{t-1})
    \approx
    \kappa_c
\]
throughout this local region. Substituting this approximation into Equation~(\ref{eq:salc_exact_importance_weights}) yields
\begin{align}
    \widetilde{\omega}_i^{(c)}
    &\approx
    \frac{
        p_c(\mathbf{z}_{t-1,i})/\kappa_c
    }{
        \displaystyle
        \sum_{j=1}^{|\mathcal{D}_t|}
        p_c(\mathbf{z}_{t-1,j})/\kappa_c
    } 
    =
    \frac{
        p_c(\mathbf{z}_{t-1,i})
    }{
        \displaystyle
        \sum_{j=1}^{|\mathcal{D}_t|}
        p_c(\mathbf{z}_{t-1,j})
    }. 
    \label{eq:salc_approx_importance_weights}
\end{align}
Finally, since
\[
    p_c(\mathbf{z})
    =
    \mathcal{N}
    \left(
        \mathbf{z};
        \boldsymbol{\mu}_c,
        \boldsymbol{\Sigma}_c
    \right),
\]
Equation~(\ref{eq:salc_approx_importance_weights}) becomes
\[
    \omega_i^{(c)}
    =
    \frac{
        \mathcal{N}
        \left(
            \mathbf{z}_{t-1,i};
            \boldsymbol{\mu}_c,
            \boldsymbol{\Sigma}_c
        \right)
    }{
        \displaystyle
        \sum_{j=1}^{|\mathcal{D}_t|}
        \mathcal{N}
        \left(
            \mathbf{z}_{t-1,j};
            \boldsymbol{\mu}_c,
            \boldsymbol{\Sigma}_c
        \right)
    },
\]
which recovers the SaLC weights in
Equation~(1).
\end{proof}

\section{Generalized Prototype Calibration View}
\label{sec:gpc_view}
We consider a class-specific calibrator $\mathcal{T}_c$ that maps features from the previous feature space to the new feature space. Given normalized similarity weights $\omega_i^{(c)}$ satisfying $\sum_{i=1}^{|\mathcal{D}_t|}\omega_i^{(c)}=1$, we define the generalized prototype calibration objective for class $c$ as
\begin{equation}
    \mathcal{L}_{\rm GPC}^{(c)}(\mathcal{T}_c)
    =
    \sum_{i=1}^{|\mathcal{D}_t|}
    \omega_i^{(c)}
    \left\|
        \mathbf{z}_{t,i}
        -
        \mathcal{T}_c(\mathbf{z}_{t-1,i})
    \right\|_2^2 .
    \label{eq:generalized_pc_objective}
\end{equation}
We refer to this formulation as the \emph{Generalized Prototype Calibration} (GPC) view. In this view, prototype-calibration methods differ in the choice of calibrator family $\mathcal{T}_c$, the similarity geometry used to define $\omega_i^{(c)}$, and the prototype statistics being updated. SaLC corresponds to the class-specific affine instance of this objective, where $\mathcal{T}_c(\mathbf{s})=\mathbf{A}_c\mathbf{s}+\mathbf{b}_c$, with Gaussian similarity weights and a closed-form weighted least-squares solution.

\subsection{Translation-based Calibration as a Special Case of SaLC}

\emph{Translation-based} calibration methods~\citep{yu_sdc_2020, magistri_EFC_2024, wang2023teen} estimate how features move from task \(t-1\) to task \(t\), and then use this estimated drift to update old-class prototypes. Let
\[
    \mathbf{d}_i^{t-1\rightarrow t}
   \coloneqq
    \mathbf{z}_{t,i}-\mathbf{z}_{t-1,i}
\]
denote the feature drift of sample \(i\). These methods typically update the old-class mean as
\begin{equation}
    \boldsymbol{\mu}_c'
    =
    \boldsymbol{\mu}_c
    +
    \nu
    \sum_{i=1}^{\lvert \mathcal{D}_t \rvert}
    \omega_i^{(c)}
    \mathbf{d}_i^{t-1\rightarrow t},
    \label{eq:drift_calibration}
\end{equation}
where \(\nu\) is a scaling hyperparameter.

We now show that translation-based calibration is a \emph{translation-restricted} instance of SaLC. Specifically, restrict the affine calibrator to
\[
    \mathcal{T}_c(\mathbf{s}) = \mathbf{s}+\mathbf{b}_c,
    \qquad\text{equivalently}\qquad
    \mathbf{A}_c=\mathbf{I}_M .
\]
Under this restriction, the calibration objective in ~Equation~(\ref{eq:generalized_pc_objective}) becomes
\begin{equation}
    \min_{\mathbf{b}_c}
    \sum_{i=1}^{\lvert \mathcal{D}_t \rvert}
    \omega_i^{(c)}
    \left\|
        \mathbf{d}_i^{t-1\rightarrow t}
        -
        \mathbf{b}_c
    \right\|_2^2 . \nonumber
\end{equation}
Since the weights are normalized, the optimal translation has the closed form
\begin{equation}
    \widehat{\mathbf{b}}_c
    =
    \sum_{i=1}^{\lvert \mathcal{D}_t \rvert}
    \omega_i^{(c)}
    \mathbf{d}_i^{t-1\rightarrow t}.
    \label{eq:gpc_drift_solution} \nonumber
\end{equation} 
Substituting \(\widehat{\mathbf{b}}_c\) into the prototype update gives
\[
    \boldsymbol{\mu}_c'
    =
    \boldsymbol{\mu}_c
    +
    \nu \widehat{\mathbf{b}}_c,
\]
which recovers ~Equation~(\ref{eq:drift_calibration}). Thus, Translation-based calibration can be viewed as a special case of SaLC in which the calibrator is restricted to a class-specific translation. This restriction prevents drift-only methods from modeling \emph{scaling}, \emph{rotation}, or \emph{shearing} effects in the feature space, motivating the more general linear and affine calibrators.

\subsection{Recovering Existing Drift Weights from SaLC Similarity Weights}

Translation-based methods differ primarily in how they define the similarity weights \(\omega_i^{(c)}\). We next show that the SaLC similarity weights provide a unified view of these weighting schemes.

Define the previous-space displacement between sample \(i\) and old class \(c\) as
\[
    \boldsymbol{\Delta}_{i,c}
   \coloneqq
    \mathbf{z}_{t-1,i}-\boldsymbol{\mu}_c .
\]
The SaLC similarity weight can be written as
\begin{equation}
    \omega_i^{(c)}
    =
    \frac{
        \exp\left(
            -\frac{1}{2}
            \boldsymbol{\Delta}_{i,c}^{\top}
            \boldsymbol{\Sigma}_c^{-1}
            \boldsymbol{\Delta}_{i,c}
        \right)
    }
    {
        \sum_{j=1}^{\lvert \mathcal{D}_t \rvert}
        \exp\left(
            -\frac{1}{2}
            \boldsymbol{\Delta}_{j,c}^{\top}
            \boldsymbol{\Sigma}_c^{-1}
            \boldsymbol{\Delta}_{j,c}
        \right)
    } .
    \label{eq:gpc_gaussian_weight}
\end{equation}
The Gaussian determinant term is omitted because it is constant with respect to \(i\) for a fixed class \(c\), and therefore cancels under normalization.

\begin{table*}[t]
\centering
\caption{Existing prototype calibration methods under the GPC view. Methods differ in the calibrator, similarity geometry, and calibrated prototype statistics.}
\label{tab:gpc_instances}

{
\setlength{\tabcolsep}{4pt}
\begin{tabularx}{\textwidth}{
    @{}
    >{\raggedright\arraybackslash}p{0.22\textwidth}
    >{\raggedright\arraybackslash}p{0.27\textwidth}
    >{\raggedright\arraybackslash}X
    >{\raggedright\arraybackslash}p{0.14\textwidth}
    @{}
}
\toprule
\textbf{Method}
& \textbf{Calibrator \(\mathcal{T}_c\)}
& \textbf{Similarity geometry}
& \textbf{Statistics} \\
\midrule

SDC
& \(\mathbf{s}+\mathbf{b}_c\)
& Isotropic covariance
& Mean \\

EFC
& \(\mathbf{s}+\mathbf{b}_c\)
& Shared EFM metric
& Mean \\

TEEN
& Translation in normalized space
& Normalized feature geometry
& Mean \\

LDC/FCS/\allowbreak AdaGauss
& Shared network \(\mathcal{T}_{\phi}\)
& Uniform or implicit weights
& Mean/Gaussian \\

SaLC
& \(\mathbf{A}_c\mathbf{s}+\mathbf{b}_c\)
& Class-specific Gaussian geometry
& Mean/Gaussian \\

\bottomrule
\end{tabularx}
}
\end{table*}

\begin{algorithm*}[ht]
\caption{Overall model training for the proposed method}
\label{alg:method}
\begin{algorithmic}[1]
\Require Data stream $\data=\{ \data_1, \ldots, \data_T \}$, Model $\{f_\theta, \varphi\}$, Decoupler $\mathcal{P}_\phi$, Hyperparameters $\alpha, \beta, \gamma, \tau$

\Statex \textit{\# Train the model on the initial task.}
\For{each minibatch $\mathcal{B} \subset \data_1$}
  \State Train with loss $\Loss_1 = \Loss_{\rm Cls}$ (with SLA \citep{lee_sla_2020} rotations).
\EndFor
\Statex \textit{\# Post-training: estimate class-wise prototypes for all classes in $\mathcal{C}_1$.}
\State Create new prototypes $ \left\{\left( \boldsymbol{\mu}_{c},  \boldsymbol{\Sigma}_{c}\right) \bigl| c \in \mathcal{C}_{1} \right\}$.

\For {$t=2,\dots,T$}
  \Statex \textit{\# During training: update the model on the new task $t$.}
  \For{each minibatch $\mathcal{B} \subset \data_t$}
    \State Train with loss $\Loss_t = \Loss_{\rm Cls} + \alpha \Loss_{\rm DCAL} + \beta \Loss_{\rm OCR} + \gamma \Loss_{\rm KD}$.
  \EndFor

  \Statex \textit{\# Post-training: construct prototypes for new classes.}
  \State Create new prototypes $ \left\{\left( \boldsymbol{\mu}_{c},  \boldsymbol{\Sigma}_{c}\right) \bigl| c \in \mathcal{C}_{t} \right\}$.

  \Statex \textit{\# Calibrate stored prototypes of old classes to align them with the new feature space.}
  \For{$c \in \mathcal{C}_{1:t-1}$}
    \State Estimate the class-specific SaLC parameters $\widehat{\mathbf{A}}_{c}$ and $\widehat{\mathbf{b}}_c$ using Equation~(2).
    \State Update $\boldsymbol{\mu}_{c} \leftarrow \widehat{\mathbf{A}}_{c}
    \boldsymbol{\mu}_c
    +
    \widehat{\mathbf{b}}_c, \text{ and }  
    \boldsymbol{\Sigma}_{c} \leftarrow \widehat{\mathbf{A}}_{c} \boldsymbol{\Sigma}_{c} \widehat{\mathbf{A}}_{c}^\top$.
  \EndFor
\EndFor
\end{algorithmic}
\end{algorithm*}

\paragraph{Instantiation of existing methods.}
\begin{enumerate}
    \item \textbf{SDC}~\citep{yu_sdc_2020, wu2025macil} uses a \emph{translation-only} calibration model, corresponding to \(\mathbf{A}_c=\mathbf{I}_M\). Its similarity measure can be recovered by assuming an isotropic covariance,
    \[
        \boldsymbol{\Sigma}_c = \sigma^2 \mathbf{I}_M .
    \]
    Under this assumption, ~Equation~(\ref{eq:gpc_gaussian_weight}) depends only on the Euclidean distance between the old feature representation \(\mathbf{z}_{t-1,i}\) and the stored prototype \(\boldsymbol{\mu}_c\).

    \item \textbf{EFC}~\citep{magistri_EFC_2024} can also be interpreted as a \emph{translation-only} calibration method. However, instead of using the class-specific precision matrix \(\boldsymbol{\Sigma}_c^{-1}\), EFC uses a shared cumulative Elastic Feature Matrix, denoted by \(\mathbf{E}_{t-1}\). In the GPC view, this corresponds to replacing
    \[
        \boldsymbol{\Sigma}_c^{-1}
        \quad\text{with}\quad
        \mathbf{E}_{t-1}.
    \]
    Thus, EFC computes similarity using a shared feature-importance geometry rather than a class-specific covariance geometry.

    \item \textbf{TEEN}~\citep{wang2023teen} computes similarity in a \emph{normalized feature space}. Let
    \[
        \bar{\mathbf{z}}_{t-1,i}
        =
        \frac{\mathbf{z}_{t-1,i}}
        {\|\mathbf{z}_{t-1,i}\|_2},
        \qquad
        \bar{\boldsymbol{\mu}}_c
        =
        \frac{\boldsymbol{\mu}_c}
        {\|\boldsymbol{\mu}_c\|_2},
    \]
    and define
    \[
        \bar{\boldsymbol{\Delta}}_{i,c}
        =
        \bar{\mathbf{z}}_{t-1,i}
        -
        \bar{\boldsymbol{\mu}}_c .
    \]
    TEEN can then be viewed as using an isotropic metric in this normalized space, with the temperature parameter controlling the sharpness of the resulting similarity weights. It further replaces the paired feature drift \(\mathbf{d}_i^{t-1\rightarrow t}\) with a prototype-relative drift of the form
    \[
        \mathbf{d}_{i,c}^{\rm TEEN}
        =
        \mathbf{z}_{t,i}
        -
        \boldsymbol{\mu}_c .
    \]
\end{enumerate}

\subsection{Learnable Calibration as a Neural Instantiation}

Existing learnable prototype calibration methods~\citep{gomezvilla_ldc_2024, Li_FCS_2024, shi_prl_2024, rypesc_adagauss_2024} can also be recovered from ~Equation~(\ref{eq:generalized_pc_objective}). These methods replace the affine calibrator \(\mathcal{T}_c\) with a shared learnable network \(\mathcal{T}_{\phi}\), and typically minimize
\begin{equation}
    \mathcal{L}_{\rm LPC}(\mathcal{T}_{\phi})
    =
    \sum_{i=1}^{\lvert \mathcal{D}_t \rvert}
    \left\|
        \mathbf{z}_{t,i}
        -
        \mathcal{T}_{\phi}(\mathbf{z}_{t-1,i})
    \right\|_2^2 .
    \label{eq:lpc_objective}
    \nonumber
\end{equation}
This is a special case of ~Equation~(\ref{eq:generalized_pc_objective}) obtained by setting
\[
    \mathcal{T}_c \equiv \mathcal{T}_{\phi}
    \quad\text{for all } c,
    \qquad
    \omega_i^{(c)} = \frac{1}{\lvert \mathcal{D}_t \rvert}.
\]
That is, learnable calibration methods generally use a \emph{shared} calibrator and \emph{uniform} sample weights, whereas SaLC uses class-specific similarity weights and admits a closed-form class-specific linear or affine solution.

After training, the stored old prototypes are updated by applying the calibrator to the stored prototype statistics. If only class means are stored, then
\[
    \boldsymbol{\mu}_c'
    =
    \mathcal{T}_c(\boldsymbol{\mu}_c).
\]
If full Gaussian prototypes are stored, one may sample
\[
    \mathbf{s} \sim \mathcal{N}(\boldsymbol{\mu}_c,\boldsymbol{\Sigma}_c)
\]
and calibrate each sample as \(\mathbf{s}'=\mathcal{T}_c(\mathbf{s})\).

This unified view shows that prototype calibration methods mainly differ along three axes: \emph{the form of the calibrator} \(\mathcal{T}_c\), \emph{the geometry used to compute similarity weights} \(\omega_i^{(c)}\), and \emph{the prototype statistics being calibrated}. Table~\ref{tab:gpc_instances} summarizes how representative calibration methods fit into the GPC view. Translation-based methods correspond to translation-only calibrators, learnable calibration methods instantiate a shared neural calibrator, and SaLC uses class-specific similarity weights with a closed-form affine solution.

\section{Complete Training and Calibration Procedure}
\label{apdx:algorithm}
Algorithm~\ref{alg:method} summarizes the complete incremental training and prototype-calibration procedure.

\section{Space and Time Complexity}
\label{apdx:time_complexity}
\paragraph{Memory requirements:} During incremental training, our approach additionally maintains the frozen previous-task extractor and the DCAL decoupler. These components are not required at inference. After completing training, inference requires storing the feature extractor and $|\mathcal{C}_{1:T}|M$ parameters for class means and $|\mathcal{C}_{1:T}| \frac{M \times (M+1)}{2}$ parameters for the inverses of the class covariances, as in FeCAM \citep{goswami_fecam_2023} and AdaGauss \citep{rypesc_adagauss_2024}.

\paragraph{Overall training time:} Table \ref{tab:training_times} shows that the overall training time for our method is longer than AdaGauss and EFC, but much shorter than PRAKA. On average, our method takes 11\% longer to train than AdaGauss. We use one A100 GPU with 12 data-loading workers to train the models. Although DCAL increases training time, SaLC offsets part of the computational cost by eliminating iterative training for prototype calibration. 

\begin{table}[ht]
\centering
\caption{Comparison of total training times for different methods on TinyImageNet $(T=10)$.}
\label{tab:training_times}
{
\setlength{\tabcolsep}{6pt}
\begin{tabular}{lc}
\hline
\textbf{Method} & \textbf{Training time (hr)} \\
\hline
PRAKA    & 9.68 $\pm$ 0.36 \\
PRL      & 5.00 $\pm$ 0.07 \\
EFC      & 3.52 $\pm$ 0.15 \\
AdaGauss & 4.70 $\pm$ 0.14 \\
Ours     & 5.25 $\pm$ 0.24 \\
\hline
\end{tabular}}
\end{table}

\begin{figure*}[ht]
    \centering
    \includegraphics[width=0.95\linewidth]
    {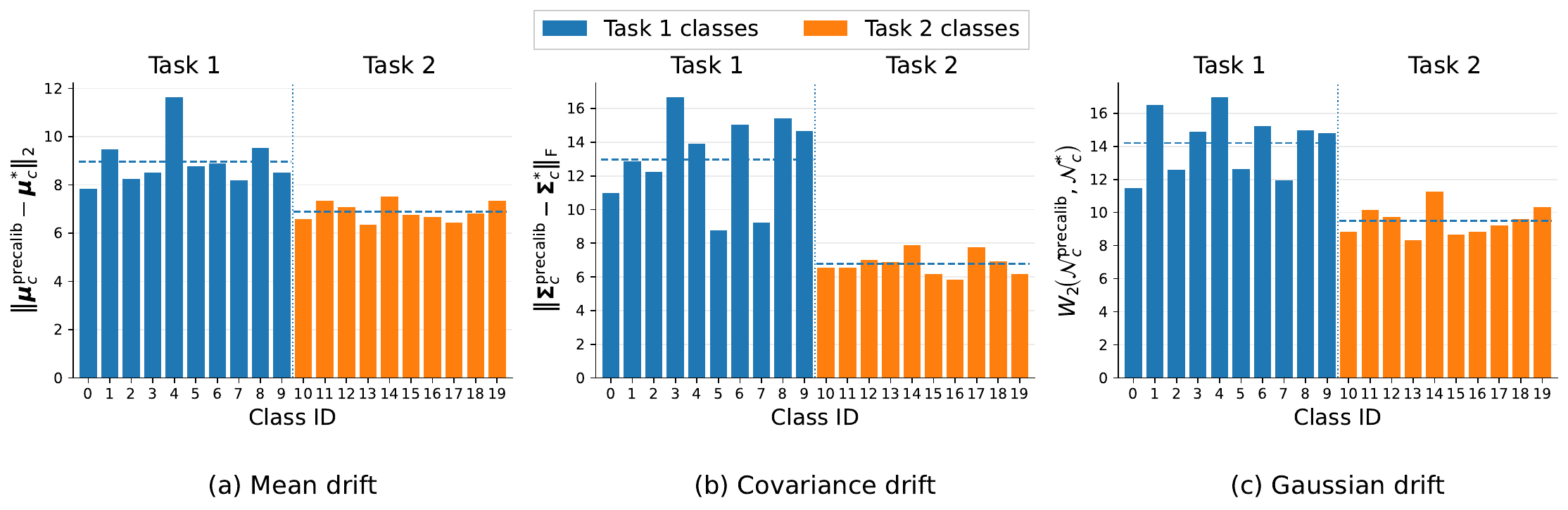}
    \caption{
        Class-dependent prototype drift for classes introduced in Tasks~1 and~2. Each bar measures the discrepancy between a stored pre-calibration prototype and the corresponding oracle prototype $\mathcal{N}^{*}(\mathbf{\mu}_c^*, \mathbf{\Sigma}_c^*)$ recomputed in the new feature space, using (a) the $\ell_2$ distance between prototype means, (b) the Frobenius norm of the difference between their covariance matrices, and (c) the Wasserstein-2 distance between the corresponding Gaussian distributions. Dashed horizontal lines denote the mean within each task cohort. Although the average drift can differ across task cohorts, the key observation is the substantial variation among classes introduced within the same task, indicating that different class regions undergo different degrees of representation change.
    }
    \label{fig:prototype_drift}
\end{figure*}

\paragraph{Calibration time:} 
For each old class \(c\), computing the Gaussian similarity weights and forming the weighted least-squares matrices requires
\(\mathcal{O}(NM^2)\) operations, where \(N = |\mathcal{D}_t|\) is the number of new-task samples and \(M\) is the feature dimension. Solving the resulting \((M+1)\)-dimensional linear system and transforming the full covariance matrix require \(\mathcal{O}(M^3)\) operations. Therefore, for \(K = |\mathcal{C}_{1:t-1}|\) old classes, the overall time complexity of SaLC is
\[
\mathcal{O}\!\left(K\left(NM^2 + M^3\right)\right).
\]
For fixed \(N\) and \(M\), as in our experimental setting, SaLC scales linearly with the number of old classes. Unlike iterative calibration methods, SaLC does not require gradient-based optimization over multiple epochs or Monte Carlo sampling followed by re-estimation of Gaussian statistics. 

We compare the average wall-clock times required for prototype calibration in Table \ref{tab:calibration_times}, which demonstrates that our SaLC is approximately $57\times$ faster than the AdaGauss calibrator while taking slightly longer than the unweighted least-squares version (ULC). 

\begin{table}[ht]
\centering
\caption{Comparison of times required by different methods for full Gaussian calibration across tasks on TinyImageNet $(T=10)$.}
\label{tab:calibration_times}
\setlength{\tabcolsep}{6pt}
\begin{tabular}{lc}
\hline
\textbf{Strategy} & \textbf{Calibration time (sec)} \\
\hline
ULC       & 4.90 $\pm$ 0.06 \\
AdaGauss Calib.   & 316.55 $\pm$ 1.14 \\
SaLC (ours)              & 5.52 $\pm$ 0.78 \\
\hline
\end{tabular}
\end{table}

\newpage
\section{Extended Experiments and Details}

\subsection{Class-dependent prototype drift} \label{apdx:precalib_drift}
Figure~\ref{fig:prototype_drift} shows that the magnitude of prototype drift is not uniform across classes. Although the average drift may differ between task cohorts, such differences can partly reflect the different numbers of subsequent updates experienced by their prototypes. More importantly, substantial variation is observed among classes introduced within the same task. Classes learned together exhibit different degrees of mean displacement, covariance change, and Wasserstein distance $W_2(\mathcal{N}_{c}^{\rm precalib}, \mathcal{N}_{c}^{\rm oracle})$ between their pre-calibration and oracle Gaussian prototypes, where $\mathcal{N}_{c}^{\rm precalib}=\mathcal{N}(\boldsymbol{\mu}_{c}^{\rm precalib},\boldsymbol{\Sigma}_{c}^{\rm precalib})$ and $\mathcal{N}_{c}^{\rm oracle}=\mathcal{N}(\boldsymbol{\mu}_{c}^{\rm oracle},\boldsymbol{\Sigma}_{c}^{\rm oracle})$. The Wasserstein-2 distance is defined as
\begin{equation}
\begin{gathered}
W_2\!\left(
\mathcal{N}_{c}^{\rm precalib},
\mathcal{N}_{c}^{\rm oracle}
\right)
=
\left\|
\boldsymbol{\mu}_{c}^{\rm precalib}
-
\boldsymbol{\mu}_{c}^{\rm oracle}
\right\|_2^2
\\
+
\operatorname{tr}\!\Bigl(
\boldsymbol{\Sigma}_{c}^{\rm precalib}
+
\boldsymbol{\Sigma}_{c}^{\rm oracle}
-
2\Bigl[
(\boldsymbol{\Sigma}_{c}^{\rm oracle})^{1/2}
\\
\boldsymbol{\Sigma}_{c}^{\rm precalib}
(\boldsymbol{\Sigma}_{c}^{\rm oracle})^{1/2}
\Bigr]^{1/2}
\Bigr).
\end{gathered}
\label{eq:w2_gaussian_prototype_drift}
\nonumber
\end{equation}

This within-task heterogeneity indicates that the evolving feature extractor transforms different class regions differently, motivating class-specific prototype calibration rather than a single shared mapping for all old classes.

\begin{table*}[ht]
\centering
\caption{Comparison of final accuracy $(\text{Acc}_T)$ and average
incremental accuracy $\left(\overline{\text{Acc}}_{1:T}\right)$ under
warm-start intermediate, and cold-start protocols on CIFAR100. Results are
reported as means and standard deviations over five class orderings.
The best and second-best results within each protocol are highlighted in
\textbf{bold} and \underline{underlined}, respectively.}
\label{tab:start_protocol_cifar}
\setlength{\tabcolsep}{4pt}
\renewcommand{\arraystretch}{1.05}
{
\resizebox{\textwidth}{!}{%
\begin{tabular}{@{}lcccccc@{}}
\hline
\multirow{2}{*}{Method}
& \multicolumn{2}{c}{Warm Start $(N_1=50)$}
& \multicolumn{2}{c}{Intermediate $(N_1=25)$}
& \multicolumn{2}{c}{Cold Start $(N_t=10)$} \\
\cline{2-3}\cline{4-5}\cline{6-7}
& $\text{Acc}_T$
& $\overline{\text{Acc}}_{1:T}$
& $\text{Acc}_T$
& $\overline{\text{Acc}}_{1:T}$
& $\text{Acc}_T$
& $\overline{\text{Acc}}_{1:T}$ \\
\hline
FeCAM \citep{goswami_fecam_2023}
& 60.09 $\pm$ 0.54
& \underline{69.36 $\pm$ 0.62}
& 45.33 $\pm$ 0.76
& 56.33 $\pm$ 1.40
& 32.40 $\pm$ 0.40
& 48.30 $\pm$ 0.90 \\

PRL \citep{shi_prl_2024}
& \underline{61.80 $\pm$ 0.62}
& 68.96 $\pm$ 0.86
& 55.63 $\pm$ 1.12
& 63.33 $\pm$ 1.65
& 43.43 $\pm$ 2.70
& 55.85 $\pm$ 2.39 \\

FCS \citep{Li_FCS_2024}
& 60.14 $\pm$ 0.51
& 68.82 $\pm$ 0.75
& 50.25 $\pm$ 1.23
& 60.58 $\pm$ 1.92
& 36.15 $\pm$ 2.88
& 51.22 $\pm$ 2.24 \\

AdaGauss \citep{rypesc_adagauss_2024}
& 61.70 $\pm$ 1.41
& 68.76 $\pm$ 0.97
& \underline{57.92 $\pm$ 0.39}
& \underline{66.38 $\pm$ 0.62}
& \underline{51.50 $\pm$ 1.00}
& \underline{63.50 $\pm$ 1.04} \\

DPCR \citep{he_dpcr_2025}
& 46.86 $\pm$ 0.54
& 57.61 $\pm$ 0.74
& 53.33 $\pm$ 0.33
& 63.00 $\pm$ 0.93
& 49.94 $\pm$ 0.70
& 61.92 $\pm$ 1.64 \\
\hline
Ours
& \textbf{66.03 $\pm$ 1.41}
& \textbf{71.99 $\pm$ 0.92}
& \textbf{63.16 $\pm$ 0.30}
& \textbf{69.33 $\pm$ 0.74}
& \textbf{56.58 $\pm$ 0.66}
& \textbf{67.54 $\pm$ 0.93} \\
\hline
\end{tabular}%
}
}
\end{table*}
\begin{table*}[ht]
\centering
\caption{Comparison of final accuracy $(\text{Acc}_T)$ and average
incremental accuracy $\left(\overline{\text{Acc}}_{1:T}\right)$ under
warm-start, intermediate, and cold-start protocols on ImageNet100. Results
are reported as means and standard deviations over five class orderings.
The best and second-best available results within each protocol are
highlighted in \textbf{bold} and \underline{underlined}, respectively.}
\label{tab:start_protocol_imagenet}
\setlength{\tabcolsep}{4pt}
\renewcommand{\arraystretch}{1.05}
{
\resizebox{\textwidth}{!}{%
\begin{tabular}{@{}lcccccc@{}}
\hline
\multirow{2}{*}{Method}
& \multicolumn{2}{c}{Warm Start $(N_1=50)$}
& \multicolumn{2}{c}{Intermediate $(N_1=25)$}
& \multicolumn{2}{c}{Cold Start $(N_t=10)$} \\
\cline{2-3}\cline{4-5}\cline{6-7}
& $\text{Acc}_T$
& $\overline{\text{Acc}}_{1:T}$
& $\text{Acc}_T$
& $\overline{\text{Acc}}_{1:T}$
& $\text{Acc}_T$
& $\overline{\text{Acc}}_{1:T}$ \\
\hline
FeCAM \citep{goswami_fecam_2023}
& \textbf{68.68 $\pm$ 0.48}
& \textbf{77.02 $\pm$ 0.35}
& \underline{57.52 $\pm$ 0.59}
& \underline{67.01 $\pm$ 0.87}
& 38.70 $\pm$ 1.00
& 54.80 $\pm$ 0.50 \\

PRL \citep{shi_prl_2024}
& \underline{65.28 $\pm$ 0.79}
& \underline{73.62 $\pm$ 0.42}
& 57.40 $\pm$ 1.01
& 66.44 $\pm$ 0.95
& 48.21 $\pm$ 0.59
& 60.91 $\pm$ 0.60 \\

FCS \citep{Li_FCS_2024}
& 57.38 $\pm$ 1.15
& 66.62 $\pm$ 1.02
& 40.96 $\pm$ 2.02
& 58.65 $\pm$ 1.22
& 35.74 $\pm$ 3.58
& 52.00 $\pm$ 3.45 \\

AdaGauss \citep{rypesc_adagauss_2024}
& 59.07 $\pm$ 0.84
& 68.30 $\pm$ 1.36
& 55.33 $\pm$ 0.73
& 66.91 $\pm$ 0.49
& 50.78 $\pm$ 0.84
& 65.21 $\pm$ 0.42 \\

DPCR \citep{he_dpcr_2025}
& 44.92 $\pm$ 1.60
& 56.87 $\pm$ 2.20
& 52.41 $\pm$ 1.03
& 64.98 $\pm$ 0.54
& \textbf{53.32 $\pm$ 0.58}
& \underline{67.12 $\pm$ 0.85} \\
\hline
Ours
& 58.85 $\pm$ 1.64
& 67.43 $\pm$ 2.21
& \textbf{58.62 $\pm$ 0.41}
& \textbf{69.26 $\pm$ 0.39}
& \underline{53.30 $\pm$ 1.02}
& \textbf{67.86 $\pm$ 0.72} \\
\hline
\end{tabular}%
}
}
\end{table*}

\begin{table*}[t]
\caption{Ablation study on $T=10$ and $T=20$ settings on ImageNet100. We use AdaGauss as the baseline and ablate our proposed components DCAL, OCR and SaLC. Results are reported as mean $\pm$ standard deviation over five class orderings.}
\label{tab:ablation_study_imagenet100}
\centering
\setlength{\tabcolsep}{5pt}
\renewcommand{\arraystretch}{1.05}
\begin{tabular}{@{}ccl|cc|cc@{}}
\toprule
& & & \multicolumn{2}{c|}{$T=10$}
& \multicolumn{2}{c}{$T=20$} \\
\cmidrule(lr){4-5}\cmidrule(l){6-7}
Contrastive Learning
& OCR
& Calibrator
& $\mathrm{Acc}_T$
& $\overline{\mathrm{Acc}}_{1:T}$
& $\mathrm{Acc}_T$
& $\overline{\mathrm{Acc}}_{1:T}$ \\
\midrule

$\times$
& $\times$
& baseline
& $50.78 \pm 0.84$
& $65.21 \pm 0.42$
& $41.53 \pm 1.01$
& $57.15 \pm 0.61$ \\

$\times$
& $\times$
& SaLC
& $51.27 \pm 0.39$
& $65.26 \pm 0.40$
& $42.72 \pm 2.94$
& $57.23 \pm 3.35$ \\

\midrule

Same-Space (SS)
& $\times$
& SaLC
& $50.51 \pm 0.59$
& $65.33 \pm 0.72$
& $41.83 \pm 1.00$
& $56.70 \pm 1.52$ \\

DCAL
& $\times$
& SaLC
& $52.35 \pm 0.54$
& $67.51 \pm 0.68$
& $42.54 \pm 0.51$
& $59.19 \pm 0.95$ \\

DCAL
& $\checkmark$
& SaLC
& $\mathbf{53.30 \pm 1.02}$
& $\mathbf{67.86 \pm 0.72}$
& $\mathbf{44.13 \pm 0.81}$
& $\mathbf{60.09 \pm 0.87}$ \\

\bottomrule
\end{tabular}
\end{table*}

\subsection{Warm-start and Intermediate Protocols}
\label{sec:appendix_start_protocols}

In addition to the cold-start protocol considered in the main experiments, we evaluate the proposed method under warm- and intermediate-start settings. In the \emph{warm-start} protocol, the initial task contains half of the classes (50 in case of CIFAR100 and ImageNet100), followed by ten incremental tasks with five classes each, resulting in $T=11$ tasks. Since the initial task contains a large number of classes, the representations learned during this task are sufficiently discriminative, reducing the need for continual adaptation. Consequently, methods such as FeCAM, which freezes the feature extractor after the initial task, and PRL, which retains fixed class prototypes, perform comparatively better than our method. This is expected, as the warm-start protocol favors the quality of the initial representations over the ability to continually adapt them.

By contrast, cold-start distributes classes uniformly across tasks and therefore removes this initial advantage. To bridge these two regimes, we introduce an \emph{intermediate protocol} with the task-size sequence
$(25,15,10,10,9,8,7,6,5,5)$, resulting in $T=10$ tasks. This protocol lies between warm-start and cold-start: it retains a moderately class-rich initial task, while progressively reducing the degree of class front-loading. Evaluating this intermediate regime is important because it allows us to examine whether a method remains effective as the representational advantage provided by the initial task is gradually reduced, rather than comparing only the two extreme protocols. For completeness, we also report results under the cold-start protocol $N_t=10$. Our method achieves the best final and average incremental accuracy on CIFAR100, and the best average incremental accuracy on ImageNet100 while remaining comparable to the best final accuracy. Overall, our method remains effective across different start protocols, with particularly strong performance under the more challenging
intermediate- and cold-start settings.

Tables~\ref{tab:start_protocol_cifar} and \ref{tab:start_protocol_imagenet} show that our proposed method remains effective when the incremental sequence begins with a class-rich initial task. On CIFAR100, our method achieves the highest final and average incremental accuracy under both protocols. Under warm start, it outperforms the strongest baseline by $4.23$ percentage points in final accuracy and $2.63$ points in average incremental accuracy. Under intermediate start, the corresponding improvements are $5.24$ and $2.95$ percentage points, respectively. These results indicate that the proposed framework remains beneficial even when the initial task provides a relatively strong representation, with larger gains when fewer classes are assigned to the initial task. On ImageNet100 under intermediate start, our method also achieves the highest performance, exceeding the strongest baseline by $1.10$ percentage points in final accuracy and $2.25$ points in average incremental accuracy.

\begin{table*}[ht]
\centering
\caption{Effect of decoupler architecture on model performance. We evaluate the model performance when using a decoupler with different numbers of layers, hidden-layer width scaler $(\rho)$, and batch normalization layer on CIFAR100 $(T=10)$ and TinyImageNet $(T=10)$.}
\label{tab:decoupler_arch_effect}
\setlength{\tabcolsep}{4pt}
{
\begin{tabular}{ccccccccc}
\hline
\multicolumn{3}{c}{\textbf{Decoupler architecture}}
  && \multicolumn{2}{c}{CIFAR100 $(T=10)$}
  && \multicolumn{2}{c}{TinyImageNet $(T=10)$} \\
\cline{1-3} \cline{5-6} \cline{8-9}
\noalign{\vskip 0.4ex}
Number of layers & Width scaler $(\rho)$ & Batch norm.
  && $\mathrm{Acc}_T$ & $\overline{\mathrm{Acc}}_{1:T}$
  && $\mathrm{Acc}_T$ & $\overline{\mathrm{Acc}}_{1:T}$ \\[0.1ex]
\hline
0  & –  & – 
     && 52.15 & 64.08 
     && 39.01 & 50.15 \\
1  & –  & \xmark 
     && 54.62 & 66.18 
     && 40.31 & 52.73 \\
2  & 1  & \xmark 
     && 55.05 & 66.53 
     && 40.84 & 52.88 \\
2  & 2  & \xmark 
     && 55.26 & 66.61 
     && 40.96 & 53.23 \\
2  & 8  & \xmark 
     && 55.63 & \textbf{66.98} 
     && \textbf{41.10} & 53.28 \\
2  & 32 & \xmark 
     && \textbf{55.65} & 66.95 
     && 41.09 & \textbf{53.58} \\
2  & 32 & $\checkmark$
     && 55.16 & 66.32 
     && 40.68 & 53.19 \\
\hline
\end{tabular}
}
\end{table*}

\begin{figure*}[ht]
  \centering
  \includegraphics[width=0.9\linewidth]{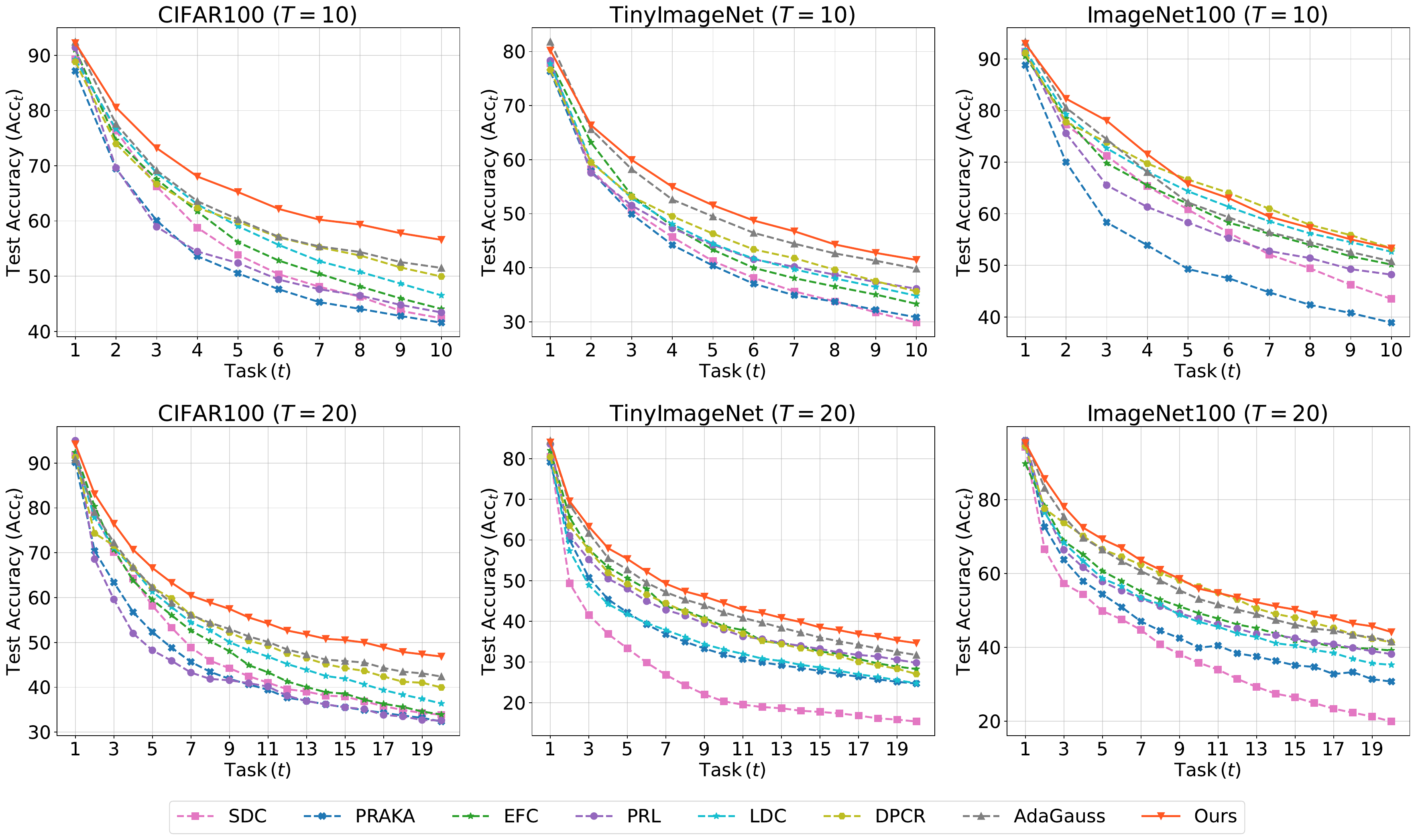}
\caption{Task-wise test accuracy (${\rm Acc}_t$) on CIFAR100, TinyImageNet, and ImageNet100 over the incremental learning sequence for representative methods that update the feature extractor. Our method outperforms the baseline methods in five out of the six settings.}
  \label{fig:test_acc_across_tasks}
\end{figure*}

\paragraph{Additional ablation on ImageNet100.} Table~\ref{tab:ablation_study_imagenet100} reports the ImageNet100 counterpart of the CIFAR100 ablation presented in the main paper. The results show trends broadly consistent with those on CIFAR100. SaLC primarily improves final accuracy over the AdaGauss baseline, while applying contrastive learning directly in the classification space does not yield consistent gains. DCAL substantially improves average incremental accuracy under both task sequences, and adding OCR improves all metrics relative to DCAL alone, producing the strongest overall results. In total, the complete model improves over the baseline by $2.52$ and $2.60$ percentage points in final accuracy for $T=10$ and $T=20$, respectively. These results show that the benefits of the proposed components extend beyond CIFAR100 to ImageNet100.

\subsection{Effect of Decoupler Architecture} \label{appendix:proj-head-arch}
We analyze how the decoupler architecture in DCAL influences the performance of EFCIL. Table~\ref{tab:decoupler_arch_effect} shows that introducing even a single-layer decoupler improves performance compared to the case without a decoupler. However, adding batch normalization~\citep{ioffe_batchnorm_2015} slightly reduces accuracy. Increasing the hidden-layer dimensionality generally leads to better results, with the best performance observed for hidden-layer scaling $\rho \geq 8$. We use the SaLC calibrator and omit the old-class repulsion loss in these experiments to isolate the effect of the decoupler architecture.

\subsection{Comparison with Alternative Closed-Form Prototype Calibrators}
\label{sec:appendix_calibrator_comparison}

We further compare SaLC with two closed-form prototype-calibration strategies while keeping the remaining components fixed. Specifically, all variants use the same DCAL and OCR configuration and differ only in the calibrator applied after each incremental task. ULC denotes an unweighted linear calibrator, obtained by assigning equal weight to all new-task samples. DPCR uses its dual-projection calibration procedure, whereas SaLC estimates a class-specific affine transformation using similarity-weighted least squares.

\begin{table}[t]
\caption{Comparison of prototype calibrators on CIFAR100, averaged over five class orderings. All methods use the same DCAL and OCR configuration. Best results are shown in bold.}
\label{tab:calibrator_comparison}
\centering
\setlength{\tabcolsep}{5pt}
\begin{tabular}{@{}lcc|cc@{}}
\toprule
& \multicolumn{2}{c|}{$T=10$}
& \multicolumn{2}{c}{$T=20$} \\
\cmidrule(lr){2-3}
\cmidrule(l){4-5}
\textbf{Prototype Calibrator}
& $\mathrm{Acc}_T$
& $\overline{\mathrm{Acc}}_{1:T}$
& $\mathrm{Acc}_T$
& $\overline{\mathrm{Acc}}_{1:T}$ \\
\midrule
ULC
& 55.30 & 67.32
& 45.10 & 57.87 \\

DPCR
& 55.40 & 67.31
& 45.08 & 57.93 \\

SaLC (ours)
& \textbf{56.58} & \textbf{67.54}
& \textbf{46.87} & \textbf{59.39} \\
\bottomrule
\end{tabular}
\end{table}

Table~\ref{tab:calibrator_comparison} shows that SaLC outperforms both ULC and DPCR. For $T=10$, SaLC improves final accuracy by 1.18 percentage points over the strongest alternative, while also achieving the highest average incremental accuracy. The gains become more pronounced for the longer $T=20$ sequence, where SaLC improves final and average incremental accuracy by 1.77 and 1.46 percentage points, respectively. By emphasizing new-task samples that are more relevant to each old class, SaLC provides more accurate class-specific calibration, particularly as the number of incremental updates increases. The results further corroborate the findings reported in the \emph{Effectiveness of SaLC} section of the main paper, where SaLC also achieves better calibration performance than the considered calibration variants.

\subsection{Evaluation with Pretrained Transformer Backbones} 
To further evaluate the effectiveness of the proposed method with pretrained backbones, we conduct additional experiments on Aircraft using DINO ViT-S/16 \citep{caron_vit_2021} under two task configurations ($T=5$ and $T=10$). As shown in Table~\ref{tab:dino_aircraft}, our method consistently outperforms all baselines, improving over the strongest baseline, AdaGauss, by 0.9 and 4.4 percentage points in final accuracy and 2.3 and 3.5 percentage points in average incremental accuracy, respectively. These results demonstrate the effectiveness of the proposed method beyond the backbone architectures considered in the main experiments.

\begin{table}[t]
\centering
\caption{Performance comparison on Aircraft using the 
DINO ViT-S/16 backbone under different task configurations.}
\label{tab:dino_aircraft}
\setlength{\tabcolsep}{5pt}
\begin{tabular}{lcccc}
\toprule
\multirow{2}{*}{Method} 
& \multicolumn{2}{c}{$T=5$} 
& \multicolumn{2}{c}{$T=10$} \\
\cmidrule(lr){2-3} \cmidrule(lr){4-5}
& ${\mathrm{Acc}}_T$ & $\overline{\mathrm{Acc}}_{1:T}$ & ${\mathrm{Acc}}_T$ & $\overline{\mathrm{Acc}}_{1:T}$ \\
\midrule
ADC      & 43.1 & 57.5 & 38.3 & 53.8 \\
LDC      & 46.3 & 59.1 & 42.9 & 57.5 \\
DPCR     & 49.2 & 60.1 & 46.7 & 59.7 \\
AdaGauss & \underline{58.5} & \underline{68.3} 
         & \underline{50.8} & \underline{63.0} \\
\midrule
Ours     & \textbf{59.4} & \textbf{70.6} 
         & \textbf{55.2} & \textbf{66.5} \\
\bottomrule
\end{tabular}
\end{table}

\subsection{Detailed Results}\label{appendix-detailed results}
We conduct experiments on three benchmark datasets: CIFAR100 \citep{krizhevsky_cifar_2009}, TinyImageNet \citep{le_tiny_2015}, and ImageNet100 \citep{russakovsky_imagenet_2015}. CIFAR100 consists of \(32\times32\)-pixel images divided into $100$ classes, each containing $500$ training images and $100$ test images. TinyImageNet comprises \(64\times64\)-pixel images divided into $200$ classes, each containing $500$ training images and $50$ test images. ImageNet100 contains $100$ classes randomly sampled from ImageNet (seed $=1993$) with $1300$ training images and $50$ test images per class. All ImageNet100 images are cropped to $224\times224$ pixels. For DCAL, we use strong augmentations such as random resized crop, random grayscale, and color jitter. For CIFAR100 and ImageNet100, each task contains $10$ classes when \(T=10\) and $5$ classes when \(T=20\). For TinyImageNet, each task contains $20$ classes when $T=10$ and $10$ classes when \(T=20 \). 

The means and standard deviations for CIFAR100, TinyImageNet, and ImageNet100 are provided in Tables \ref{tab:detailed_cifar100}, \ref{tab:detailed_tinyimagenet}, and \ref{tab:detailed_imagenet100}, respectively. Unless otherwise indicated, results are averaged over five class orderings with seeds $1993$, $42$, $7$, $8$, and $10$. Owing to their computational cost, NAPA \cite{malepathirana_napa-vq_2023} was evaluated using a single class ordering on all datasets, while PRAKA \cite{shi_praaka_2023} was evaluated using a single class ordering on ImageNet100. DS-AL \cite{zhuang_dsal_2024} was also reported as a single-run result.

For the older baselines (EWC \cite{kirkpatrick_ewc_2017}, LwF \cite{li_lwf_2017}, PASS \cite{zhu_pass_2021}, IL2A \cite{zhu_il2a_2021}, SSRE \cite{zhu_SSRE_2022}, FeTrIL \cite{petit_fetril_2023}, FeCAM \cite{goswami_fecam_2023}, and DS-AL \cite{zhuang_dsal_2024}), we quote the results reported in the EFC \cite{magistri_EFC_2024} and AdaGauss \cite{rypesc_adagauss_2024} papers. We reran recent methods, including EFC, AdaGauss ($M=128$) and DPCR, and all remaining methods with available codebases using the same class orderings. For FCS \cite{Li_FCS_2024}, we found that it performs better without self-supervised label augmentation (SLA) \cite{lee_sla_2020} in the incremental tasks, so we report the stronger variant. Finally, consistent with the PRL authors' observations, our own experiments showed that PRL \cite{shi_prl_2024} performs better without the prototype calibration step, so we categorize it accordingly.

Figure~\ref{fig:test_acc_across_tasks} further shows that our method consistently maintains higher or comparable test performance throughout the EFCIL sequence relative to the representative baselines with and without prototype calibration.

Additionally, Tables \ref{tab:detailed_cifar100}, \ref{tab:detailed_tinyimagenet}, and \ref{tab:detailed_imagenet100} present a performance comparison with methods that freeze the feature extractor after the first task (FeTrIL~\citep{petit_fetril_2023}, FeCAM~\citep{goswami_fecam_2023}, DS-AL~\citep{zhuang_dsal_2024}). Under the cold-start protocol considered here, fixed-extractor methods generally perform worse, suggesting that representations learned from the limited initial task does not transfer sufficiently to classes introduced later.

\begin{figure*}[ht]
  \centering
  \includegraphics[width=0.65\linewidth]{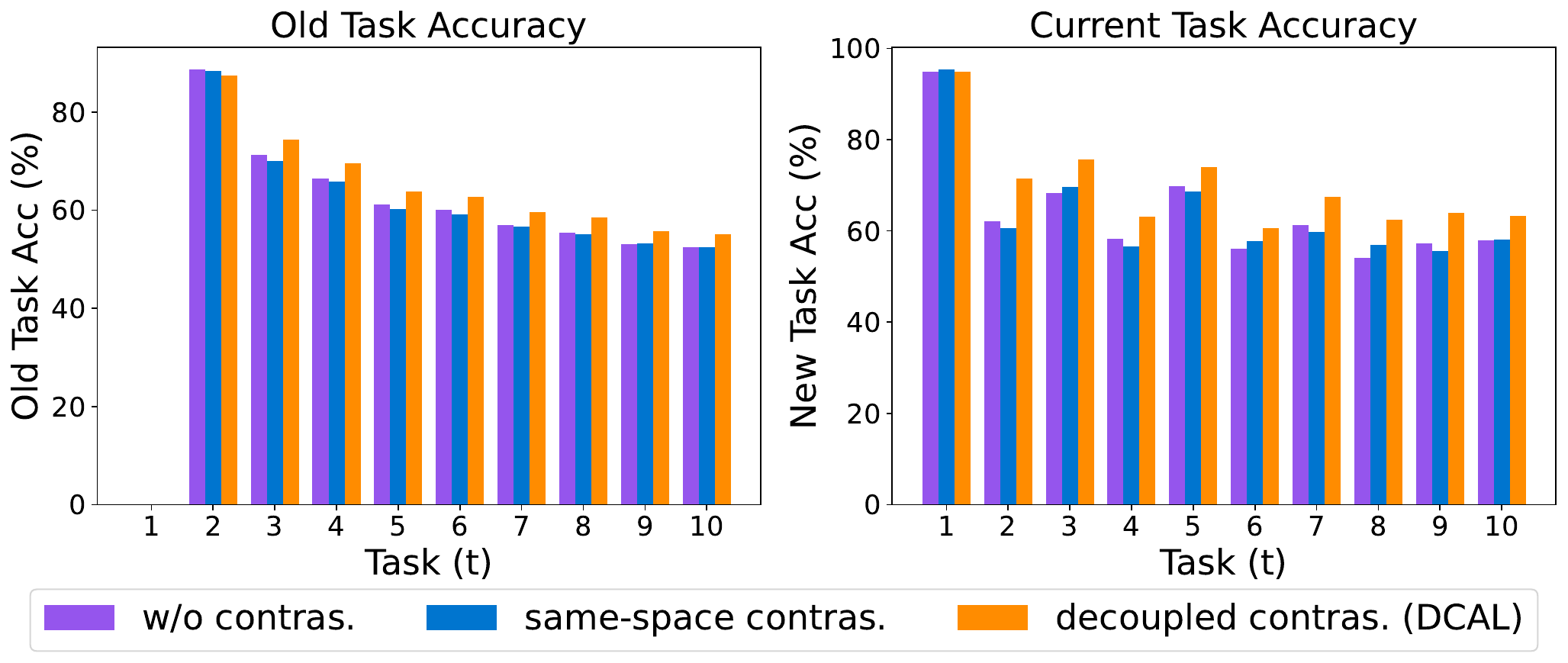}
  \caption{Old- and new-task accuracies across incremental tasks on CIFAR100 ($T=10$) under three contrastive training choices: no contrastive learning, same-space contrastive learning, and DCAL. DCAL provides a better stability-plasticity trade-off by improving retention of old classes while maintaining new-task accuracy.}
  \label{fig:old_new_accs_comparison_contras}
\end{figure*}

\subsection{Stability-plasticity analysis with DCAL}
An incremental learner must balance \emph{plasticity}, the ability to acquire knowledge from the new task, with \emph{stability}, the ability to retain knowledge learned from past tasks. Figure \ref{fig:old_new_accs_comparison_contras} compares the stability-plasticity for different contrastive training choices. Applying contrastive learning directly in the classification feature space increases plasticity in later tasks, but it reduces stability, as old-task accuracy degrades relative to the case without contrastive loss. This indicates that same-space contrastive learning can weaken the class-discriminative structure needed for previously learned classes. In contrast, decoupled DCAL consistently improves old-class performance, as reflected by higher old-task accuracy while maintaining better plasticity. This observation is consistent with the intuition that the decoupler enables contrastive learning to capture more transferable class-discriminative structure without disrupting the classification features \citep{ma_decipherprojhead_2024, ouyang_projectionhead-infobottleneck_2025}.

\subsection{Hyperparameter Effects}
\begin{figure*}[ht]
  \centering
  \includegraphics[width=0.99\linewidth]{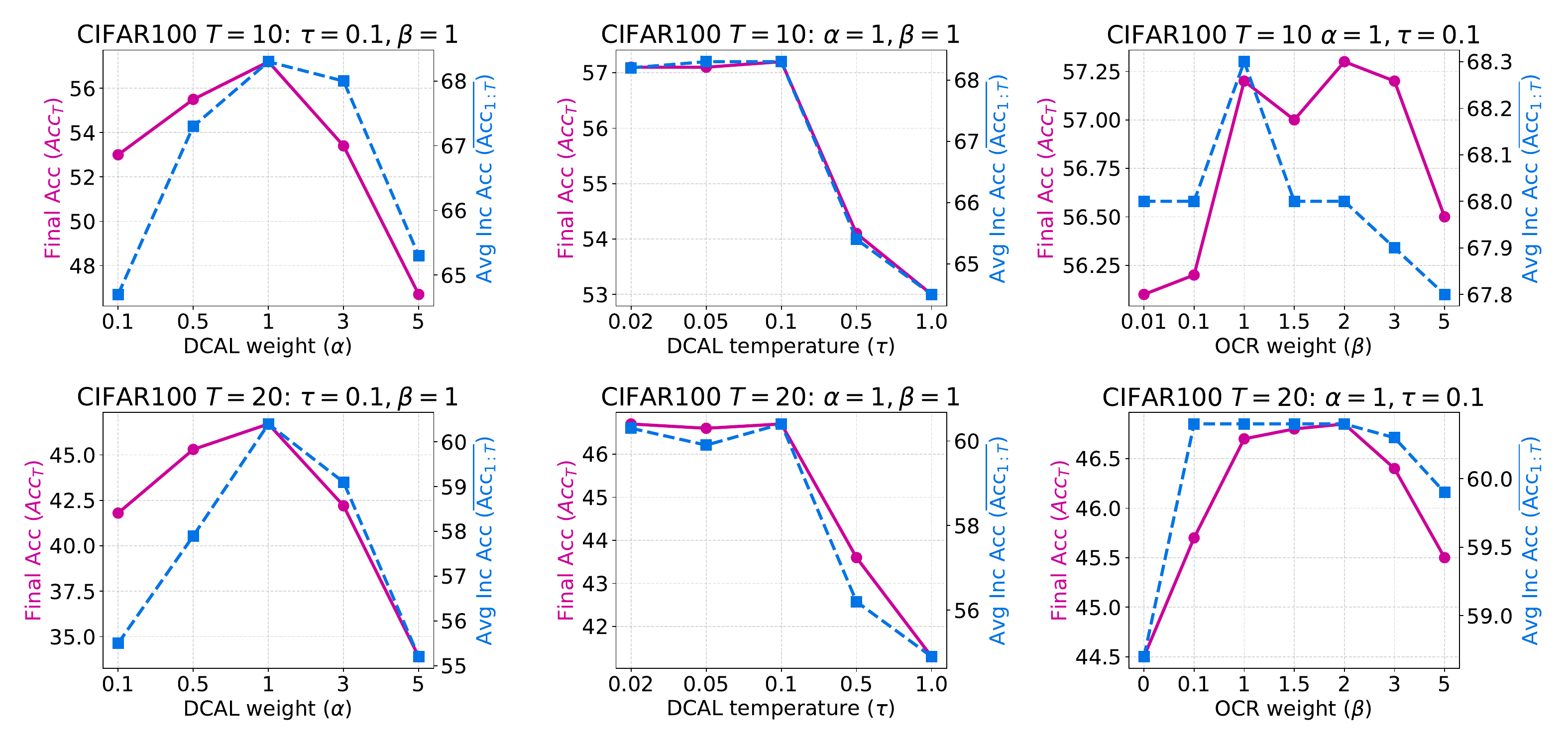}
  \caption{Performance under different hyperparameter settings on CIFAR100 in $(T=10)$ and $(T=20)$ settings. We vary the DCAL loss weight ($\alpha$), the contrastive temperature ($\tau$), and the OCR loss weight ($\beta$), while keeping all remaining hyperparameters fixed. Solid lines denote final accuracy $(\mathrm{Acc}_T)$, and dashed lines denote average incremental accuracy $(\overline{\mathrm{Acc}}_{1:T})$.}
  \label{fig:hyper_param_effect}
\end{figure*}

The hyperparameter study in Figure~\ref{fig:hyper_param_effect} highlights the effect of contrastive loss weight ($\alpha$), contrastive loss temperature ($\tau$), and old-class repulsion weight ($\beta$) on the performance of the proposed method on CIFAR100 in the $T=10$ and $T=20$ settings. The results indicate that $\alpha$ exhibits a clear trend: performance consistently improves up to $\alpha=1$, beyond which both final and average incremental accuracies drop, suggesting that overly strong contrastive regularization interferes with class discrimination across new and past tasks in EFCIL. Similarly, $\tau$ also shows notable sensitivity: small values ($0.02$--$0.1$) maintain stable accuracy, but larger values ($\tau \geq 0.5$) significantly degrade performance, reflecting the detrimental effect of excessive softening in the contrastive similarity distribution. OCR weights $\beta \in [1, 2]$ further improve the performance for our proposed method. Overall, these results show that the best performance is obtained around $\alpha=1$, $\tau \in [0.02, 0.1]$, and $\beta \in [1, 2]$.

\begin{table*}[ht]
\centering
\caption{Comparison of final accuracy $(\text{Acc}_T)$ and average incremental accuracy $\left(\overline{\text{Acc}}_{1:T}\right)$ on CIFAR100. Unless otherwise indicated, results are reported as means and standard deviations over five class orderings. Results marked with $\dagger$ correspond to a single run. The best results are highlighted in \textbf{bold}.} \label{tab:detailed_cifar100}
\setlength{\tabcolsep}{8pt}
{
\begin{tabular}{lcccccc}
\hline
       \multirow{2}{*}{Method}   & \multicolumn{1}{c}{} & \multicolumn{2}{c}{Final Accuracy $\left({\text{Acc}}_T\right)$}                    && \multicolumn{2}{c}{Avg Inc Accuracy $\left(\overline{\text{Acc}}_{1:T}\right)$ }                 \\ \cline{3-4} \cline{6-7} 
         & \multicolumn{1}{c}{} & \multicolumn{1}{c}{$T=10$} & \multicolumn{1}{c}{$T=20$} && \multicolumn{1}{c}{$T=10$} & \multicolumn{1}{c}{$T=20$} \\ 
         \hline \\ 
\multicolumn{7}{c}{\textit{Methods with an evolving feature extractor without prototype calibration}}                                                     \\ \hline
EWC \citep{kirkpatrick_ewc_2017}     &                       & 31.17 $\pm$ 2.94              & 17.37 $\pm$ 2.43              && 49.14 $\pm$ 1.28              & 31.02 $\pm$ 1.15              \\
LwF  \citep{li_lwf_2017}    &                       & 32.80 $\pm$ 3.08              & 17.44 $\pm$ 0.73              && 53.91 $\pm$ 1.67              & 38.39 $\pm$ 1.05              \\
PASS \citep{zhu_pass_2021}     &                       & 30.45 $\pm$ 1.01              & 17.44 $\pm$ 0.69              && 47.86 $\pm$ 1.93              & 32.86 $\pm$ 1.03              \\
IL2A \citep{zhu_il2a_2021}    &                       & 31.70 $\pm$ 1.30              & 23.00 $\pm$ 0.90              && 48.40 $\pm$ 2.00              & 40.20 $\pm$ 1.10              \\
SSRE \citep{zhu_SSRE_2022}     &                       & 30.40 $\pm$ 0.74              & 17.52 $\pm$ 0.80              && 47.26 $\pm$ 1.91              & 32.45 $\pm$ 1.07              \\
NAPA  \citep{malepathirana_napa-vq_2023}$^\dagger$  &                       & 37.09                     & 22.25                     && 51.69                     & 39.53                     \\
PRAKA \citep{shi_praaka_2023}   &                       & 41.58 $\pm$ 1.80              & 32.37 $\pm$ 1.83                && 54.22 $\pm$ 2.46              & 45.38 $\pm$ 2.74              \\
PRL \citep{shi_prl_2024}      &                       & 43.43 $\pm$ 2.70              & 32.58 $\pm$ 3.61              && 55.85 $\pm$ 2.39              & 44.58 $\pm$ 4.20              \\
         \\ 
\multicolumn{7}{c}{\textit{Methods with a fixed feature extractor}}                                                                                  \\ \hline
FeTrIL  \citep{petit_fetril_2023} &                       & 34.94 $\pm$ 0.46              & 23.28 $\pm$ 1.24              && 51.20 $\pm$ 1.13              & 38.48 $\pm$ 1.07              \\
FeCAM \citep{goswami_fecam_2023}    &                       & 32.40 $\pm$ 0.40              & 20.60 $\pm$ 0.70              && 48.30 $\pm$ 0.90              & 34.10 $\pm$ 1.10              \\
DS‑AL \citep{zhuang_dsal_2024}$^\dagger$    &                       & 40.80                      & 31.70                      && 54.90                      & 43.20                      \\
         \\ 
\multicolumn{7}{c}{\textit{Methods with an evolving feature extractor and prototype calibration}}                                                     \\ \hline
SDC \citep{yu_sdc_2020}      &                       & 42.36 $\pm$ 0.85              & 33.88 $\pm$ 1.04              && 57.53 $\pm$ 1.02              & 48.47 $\pm$ 1.23              \\
FCS \citep{Li_FCS_2024}      &&     36.15 $\pm$ 2.88     &   20.22 $\pm$ 4.94    && 51.22 $\pm$ 2.24 & 33.47 $\pm$ 7.04                                                     \\
LDC \citep{gomezvilla_ldc_2024} &                       &    46.52 $\pm$ 1.09  &           36.37 $\pm$ 1.09   &&     61.10 $\pm$ 1.06                      &          52.20 $\pm$ 1.67  \\
EFC \citep{magistri_EFC_2024}      &                       & 44.07 $\pm$ 1.30             & 33.93 $\pm$ 1.42              && 59.25 $\pm$ 1.59              & 49.93 $\pm$ 1.93              \\
AdaGauss \citep{rypesc_adagauss_2024}&                       & 51.50 $\pm$ 1.00              & 42.40 $\pm$ 0.84              && 63.50 $\pm$ 1.04              & 55.08 $\pm$ 2.54              \\ 
DPCR \citep{he_dpcr_2025} &                      &   49.94  $\pm$ 0.70 &        39.97  $\pm$  1.16   &&      61.92 $\pm$ 1.64 &         53.98 $\pm$ 1.26 \\
CEOS-ACB \citep{xu2026revisiting} & & 46.90 $\pm$ 1.00 & 34.90 $\pm$ 1.60 && 60.20 $\pm$ 1.40 & 48.00 $\pm$ 1.30 \\
\hline
Ours     &                       & \textbf{56.58 $\pm$ 0.66}              & \textbf{46.87 $\pm$ 1.37}              && \textbf{67.54 $\pm$ 0.93}              & \textbf{59.39 $\pm$ 1.99}              \\ \hline
\end{tabular}
}
\end{table*}

\begin{table*}[ht]
\centering
\caption{Comparison of final accuracy $(\text{Acc}_T)$ and average incremental accuracy $\left(\overline{\text{Acc}}_{1:T}\right)$ on TinyImageNet. Unless otherwise indicated, results are reported as means and standard deviations over five class orderings. Results marked with $\dagger$ correspond to a single run. The best results are highlighted in \textbf{bold}.}\label{tab:detailed_tinyimagenet}
\setlength{\tabcolsep}{8pt}
{\begin{tabular}{lcccccc}
\hline
       \multirow{2}{*}{Method}   & \multicolumn{1}{c}{} & \multicolumn{2}{c}{Final Accuracy $\left({\text{Acc}}_T\right)$}                    && \multicolumn{2}{c}{Avg Inc Accuracy $\left(\overline{\text{Acc}}_{1:T}\right)$}                 \\ \cline{3-4} \cline{6-7} 
         & \multicolumn{1}{c}{} & \multicolumn{1}{c}{$T=10$} & \multicolumn{1}{c}{$T=20$} && \multicolumn{1}{c}{$T=10$} & \multicolumn{1}{c}{$T=20$} \\ 
         \hline \\ 
\multicolumn{7}{c}{\textit{Methods with an evolving feature extractor without prototype calibration}}  \\ \hline
EWC \citep{kirkpatrick_ewc_2017}      &                       & 17.60 $\pm$ 1.50              & 11.30 $\pm$ 1.20              && 32.60 $\pm$ 1.20              & 26.80 $\pm$ 1.10              \\
LwF \citep{li_lwf_2017}     &                       & 26.09 $\pm$ 1.29              & 15.02 $\pm$ 0.67              && 45.14 $\pm$ 0.88              & 32.94 $\pm$ 0.54              \\
PASS \citep{zhu_pass_2021}     &                       & 24.11 $\pm$ 0.48              & 18.73 $\pm$ 1.43              && 39.25 $\pm$ 0.90              & 32.01 $\pm$ 1.68              \\
IL2A \citep{zhu_il2a_2021}    &                       & 25.30 $\pm$ 0.90              & 19.80 $\pm$ 1.80              && 42.00 $\pm$ 1.70              & 35.50 $\pm$ 2.30              \\
SSRE \citep{zhu_SSRE_2022}    &                       & 22.93 $\pm$ 0.95              & 17.34 $\pm$ 1.06              && 38.82 $\pm$ 1.99              & 30.62 $\pm$ 1.96              \\
NAPA \citep{malepathirana_napa-vq_2023}$^\dagger$  &                       & 25.39                     & 18.11                     && 36.77                     & 30.36                     \\
PRAKA  \citep{shi_praaka_2023}  &                       & 30.85 $\pm$ 0.95              & 24.69 $\pm$ 0.86              && 43.76 $\pm$ 1.11              & 36.44 $\pm$ 1.18              \\
PRL  \citep{shi_prl_2024}    &                       & 36.12 $\pm$ 0.62              & 29.79 $\pm$ 1.74              && 47.29 $\pm$ 0.57              & 41.72 $\pm$ 1.28              \\
         &                       &                           &                           &&                           &                           \\ 
\multicolumn{7}{c}{\textit{Methods with a fixed feature extractor}}                                                                                  \\ \hline
FeTrIL \citep{petit_fetril_2023}   &                       & 30.97 $\pm$ 0.90              & 25.70 $\pm$ 0.61              && 45.60 $\pm$ 1.67              & 39.54 $\pm$ 1.19              \\
FeCAM  \citep{goswami_fecam_2023}  &                       & 30.80 $\pm$ 0.80              & 25.20 $\pm$ 0.60              && 44.50 $\pm$1.50               & 38.30 $\pm$1.10               \\
DS‑AL  \citep{zhuang_dsal_2024}$^\dagger$  &                       & 33.60                      & 26.50                      && 47.20                      & 41.60                      \\
         &                       &                           &                           &&                           &                           \\ 
\multicolumn{7}{c}{\textit{Methods with an evolving feature extractor and prototype calibration}}                                                     \\ \hline
SDC   \citep{yu_sdc_2020}   &                       & 29.85 $\pm$ 0.35              & 15.36 $\pm$ 0.97              && 44.28 $\pm$ 1.50              & 26.95 $\pm$ 1.30              \\
FCS  \citep{Li_FCS_2024}    &                       &    26.54 $\pm$ 0.82 &          15.41 $\pm$ 1.75   &&    38.02 $\pm$ 0.99                       &          26.57 $\pm$ 1.67 \\
LDC \citep{gomezvilla_ldc_2024}   &                       &    34.83 $\pm$ 0.71  &           24.76 $\pm$ 0.48   &&     47.36 $\pm$ 1.21 &          36.79 $\pm$ 0.61  \\
EFC  \citep{magistri_EFC_2024}    &                       & 33.33 $\pm$ 1.08              & 28.88 $\pm$ 0.83              && 46.87 $\pm$ 0.30              & 41.72 $\pm$ 0.92              \\
AdaGauss \citep{rypesc_adagauss_2024} &                       & 39.84 $\pm$ 0.47              & 31.72 $\pm$ 0.57              && 52.25 $\pm$ 0.55              & 45.51 $\pm$ 0.37              \\ 
DPCR \citep{he_dpcr_2025} &                       &   35.63 $\pm$ 0.54 &           27.05 $\pm$ 0.55   &&    48.31 $\pm$ 0.96                        &       41.65 $\pm$ 1.41  \\
CEOS-ACB \citep{xu2026revisiting} & & 35.80 $\pm$ 0.90 & 31.80 $\pm$ 1.00 && 49.00 $\pm$ 1.40 & 44.30 $\pm$ 1.40 \\
\hline
Ours     &                       & \textbf{41.46 $\pm$ 0.46}              & \textbf{34.64 $\pm$ 0.71}              && \textbf{53.71 $\pm$ 0.64}              & \textbf{47.72 $\pm$ 0.85}              \\ \hline
\end{tabular}}
\end{table*}

\begin{table*}[ht]
\centering
\caption{Comparison of final accuracy $(\text{Acc}_T)$ and average incremental accuracy $\left(\overline{\text{Acc}}_{1:T}\right)$ on ImageNet100. Unless otherwise indicated, results are reported as means and standard deviations over five class orderings. Results marked with $\dagger$ correspond to a single run. The best results are highlighted in \textbf{bold}.}
\label{tab:detailed_imagenet100}
\setlength{\tabcolsep}{8pt}
{\begin{tabular}{lccccccc}
\hline
       \multirow{2}{*}{Method}   & \multicolumn{1}{c}{} & \multicolumn{2}{c}{Final Accuracy $\left({\text{Acc}}_T\right)$}                    && \multicolumn{2}{c}{Avg Inc Accuracy $\left(\overline{\text{Acc}}_{1:T}\right)$}                 \\ \cline{3-4} \cline{6-7} 
         & \multicolumn{1}{c}{} & \multicolumn{1}{c}{$T=10$} & \multicolumn{1}{c}{$T=20$} && \multicolumn{1}{c}{$T=10$} & \multicolumn{1}{c}{$T=20$} \\ 
         \hline \\ 
\multicolumn{7}{c}{\textit{Methods with an evolving feature extractor without prototype calibration}}                                                      \\ \hline
EWC  \citep{kirkpatrick_ewc_2017}    &                       & 24.59 $\pm$ 4.13              & 12.78 $\pm$ 1.95              && 39.40 $\pm$ 3.05              & 26.95 $\pm$ 1.02              \\
LwF  \citep{li_lwf_2017}    &                       & 37.71 $\pm$ 2.53              & 18.64 $\pm$ 1.67              && 56.41 $\pm$ 1.03              & 40.23 $\pm$ 0.43              \\
PASS  \citep{zhu_pass_2021}   &                       & 26.40 $\pm$ 1.33              & 14.38 $\pm$ 1.22              && 45.74 $\pm$ 0.18              & 31.65 $\pm$ 0.42              \\
IL2A \citep{zhu_il2a_2021}     &                       & 27.70 $\pm$ 1.80              & 17.50 $\pm$ 1.60              && 48.40 $\pm$1.50               & 34.90 $\pm$ 0.70              \\
SSRE \citep{zhu_SSRE_2022}     &                       & 25.42 $\pm$ 1.17              & 16.25 $\pm$ 1.05              && 43.76 $\pm$ 1.07              & 31.15 $\pm$ 1.53              \\
NAPA \cite{malepathirana_napa-vq_2023}$^\dagger$    &                       & 27.30                      & 19.96                     && 43.30                      & 34.23                     \\
PRAKA \citep{shi_praaka_2023}$^\dagger$    &                       & 38.90                      & 30.72                     && 53.46                     & 45.99                     \\
PRL \citep{shi_prl_2024}      &                       & 48.21 $\pm$ 0.59              & 38.16 $\pm$ 2.57              && 60.91 $\pm$ 0.60              & 51.76 $\pm$ 2.30              \\
         &                       &                           &                           &&                           &                           \\ \hline
\multicolumn{7}{c}{\textit{Methods with a fixed feature extractor}}                                                                                  \\ \hline
FeTrIL  \citep{petit_fetril_2023} &                       & 36.17 $\pm$ 1.18              & 26.63 $\pm$ 1.45              && 52.63 $\pm$ 0.56              & 42.43 $\pm$ 2.05              \\
FeCAM \citep{goswami_fecam_2023}    &                       & 38.70 $\pm$ 1.00              & 29.00 $\pm$ 1.30              && 54.80 $\pm$ 0.50              & 44.60 $\pm$ 2.00              \\
DS‑AL \citep{zhuang_dsal_2024}$^\dagger$    &                       & 46.80                      & 36.70                      && 58.60                      & 48.50                      \\
         &                       &                           &                           &&                           &                           \\ \hline
\multicolumn{7}{c}{\textit{Methods with an evolving feature extractor and prototype calibration}}                                                     \\ \hline
SDC \citep{yu_sdc_2020}      &                       & 43.50 $\pm$ 0.96              & 19.90 $\pm$ 1.42              && 61.37 $\pm$ 1.36              & 39.48 $\pm$ 2.17              \\
FCS \citep{Li_FCS_2024}      &      & 35.74 $\pm$ 3.58                 &          22.77 $\pm$ 1.92    &&        52.00 $\pm$ 3.45                   &         40.07 $\pm$ 2.51                  \\
LDC \citep{gomezvilla_ldc_2024} &                       &    52.64 $\pm$ 0.37  &    35.24 $\pm$ 0.66   &&     65.94 $\pm$ 0.85     & 50.88 $\pm$ 0.46  \\
EFC \citep{magistri_EFC_2024}      &                       & 50.16 $\pm$ 0.75              & 39.14 $\pm$ 0.71              && 63.64 $\pm$ 0.75              & 52.68 $\pm$ 1.78              \\
AdaGauss \citep{rypesc_adagauss_2024}  &                       & 50.78 $\pm$ 0.84              & 41.53 $\pm$ 1.01              && 65.21 $\pm$ 0.42              & 57.15 $\pm$ 0.61              \\ 
DPCR \citep{he_dpcr_2025} &                       &    \textbf{53.32 $\pm$ 0.58}  &           41.36 $\pm$ 0.52  &&     67.12 $\pm$ 0.85                      &          57.93 $\pm$ 0.37  \\ 
CEOS-ACB \citep{xu2026revisiting} & & 52.70 $\pm$ 1.40 & 41.10 $\pm$ 1.30 && 65.10 $\pm$ 1.10 & 53.00 $\pm$ 1.90 \\
\hline
Ours     &                       & {53.30 $\pm$ 1.02}              & \textbf{44.13 $\pm$ 0.81}             && \textbf{67.86 $\pm$ 0.72}              & \textbf{60.09 $\pm$ 0.87}              \\ \hline
\end{tabular}}
\end{table*}


\end{document}